\documentclass{article}
\usepackage{graphicx} 
\usepackage{amsmath}
\usepackage{amsfonts}
\usepackage{physics}
\usepackage{subcaption}
\usepackage{amsthm}
\usepackage{xfrac}
\usepackage{geometry}[1.5in]
\usepackage{mathtools}
\usepackage{siunitx}
\usepackage[thinc]{esdiff}
\usepackage{amsthm}
\usepackage{mdframed}
\usepackage{bbm}
\usepackage{hyperref}
\usepackage{enumitem}
\usepackage{multirow}
\usepackage{booktabs}
\usepackage{graphicx,tikz}
\usetikzlibrary{arrows.meta}
\usepackage{url}
\usepackage[numbers,sort&compress]{natbib}
\usepackage{adjustbox}

\newmdtheoremenv{definition}{Definition}

\newcommand{\inner}[2]{\left\langle #1, #2 \right\rangle}
\newcommand{\R}{\mathbb{R}}

\newcommand{\Con}{\mathcal{C}}

\title{Many-to-Many Sparse Routing between Interpretable Features}
\author{Frank Qiu}

\begin{document}

\maketitle

\begin{abstract}
    We investigate how interpretable features combine across an MLP sublayer by fitting a sparse linear map between fixed input and output feature dictionaries, representing many-to-many feature routing. Although trained to reconstruct the MLP output, the router's individual coefficients predict the direction and magnitude of the MLP response to targeted feature interventions, even when the corresponding output features remain inactive. Across MLPs at varying depths in Qwen2.5-1.5B, we study the learned router's structural characteristics and predictive power. We identify two circuits that demonstrate how routing patterns can combine additively to produce more complex behaviors: a pronoun-and-sentence-start circuit exhibiting semantic composition, and an article-and-preposition circuit exhibiting context-dependent reinforcement. Extending our analyses to Gemma 3 1B and Qwen2.5-7B, the learned routers' structural and predictive properties persist across model families and sizes.
\end{abstract}

\section{Introduction}
Mechanistic interpretability seeks to understand a model's learned behaviors by analyzing its internal computations. A central challenge is finding interpretable units with which to describe these computations. One line of research draws on classical sparse dictionary learning \citep{olshausen1996,aharon2006,mairal2010} to approximate a model's hidden vectors as sparse linear combinations of features with simple interpretations \citep{bricken,cunningham,gao}. Recent work has investigated how features evolve across layers \citep{balcells,laptev}, how to approximate nonlinear computations using sparse features \citep{dunefsky,farnik}, and how interactions between features give rise to particular model behaviors \citep{marks,ameisen}. In this paper, we investigate how well static connections between input and output features can predict changes in an MLP's output along feature directions.

To this end, we introduce the QAP decomposition, which fits a sparse linear map between fixed input and output feature dictionaries. To our knowledge, QAP is the first method to learn static, sparse relationships between independently learned features via direct reconstruction of the MLP's output rather than its feature activations. \textbf{Throughout this paper, we refer to input features as reads and output features as writes.} The learned map represents a many-to-many routing structure from reads to writes. Although the router is trained solely to reconstruct the MLP's output, we find that individual edges predict changes along write directions under targeted input interventions, even when the corresponding write activations remain zero. By examining features' interpretations and their routing patterns, we can also identify candidate circuits and test them through interventions.

We study six MLPs at various depths in Qwen2.5-1.5B \citep{qwen}, finding evidence for feature coactivation and selective activation in both directions. Although the router's weights are static, we demonstrate through two example circuits how additive combinations of routing patterns can produce more complex behaviors, like semantic composition and context-dependent reinforcement. Finally, we extend our analyses to Gemma 3 1B \citep{gemma} and Qwen2.5-7B \citep{qwen}, finding similar routing characteristics across model families and scales. Across all three models, the router's individual edges exhibited predictive power under intervention in 17 of the 18 MLPs, with the sole exception having the highest reconstruction accuracy yet the lowest predictive power.


\section{QAP Decomposition}
Let $z$ and $u$ denote the input and output of an MLP respectively: $u = \mathrm{MLP}(z)$. For input and output feature dictionaries $P$ and $Q$, let $r_j(z)$ and $w_i(u)$ denote the feature activations with respect to $P$ and $Q$ respectively. We can describe $z$ and $u$ as linear combinations of features:
\[
z = \sum_j p_j r_j(z) + \epsilon_z \qquad \qquad u =\sum_i q_i w_i(u) + \epsilon_u
\]
This linear combination provides a decomposition of a hidden vector's semantic content in terms of interpretable features from $P$ and $Q$. QAP goes one step further and learns a many-to-many routing structure $A$ between input $P$ and output $Q$ dictionary features. For fixed $P$ and $Q$, we fit a sparse linear map $A$ and intercept $b$ by minimizing the following objective:
\begin{equation}\label{eq:objective_QAP}
    \min_{A,b} \frac{1}{2n} \sum_{t=1}^n \| u_t -   \left[QA \right]r(z_t) - b \|^2_2 + \lambda \sum_{ij} | A_{ij} |
\end{equation}

\section{Large-scale Router Characteristics} \label{s:Experiments}
Our primary experiments were conducted on the pretrained Qwen2.5-1.5B base model~\citep{qwen}, analyzing blocks $\{0,3,9,15,21,27\}$. We split the Brown corpus~\citep{brown,nltk} by document into training, validation, and test sets of 300, 100, and 100 respectively. From each document, we extracted a 512-token passage and recorded MLP inputs and outputs at 96 token positions sampled uniformly at random without replacement, yielding 28,800 training, 9,600 validation, and 9,600 test positions. For each MLP, we independently trained two Top-$k$ SAEs, each with 2,048 features and $k=16$, to reconstruct its inputs and outputs respectively. We then froze both SAEs and fit the sparse router $A$ on the training set, using the validation set for model selection. For the article-and-preposition circuit, we additionally evaluated on passages from the NLTK collection of Project Gutenberg texts \citep{nltk,gutenberg}. Additional training and evaluation details are provided in the appendix.

\subsection{Reconstruction Error vs. Router Sparsity}\label{ss:Accuracy_vs_Sparsity}
\begin{figure}[tbp]
  \centering
  \begin{minipage}[c]{0.42\linewidth}
    \centering
    \includegraphics[width=.9\linewidth]{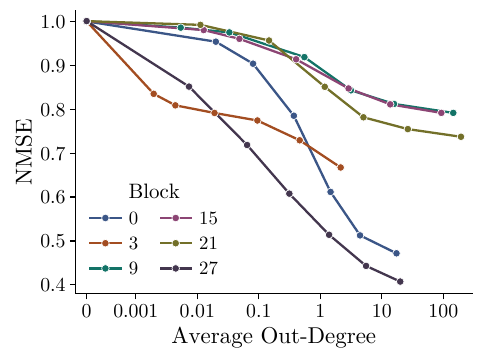}
    \captionof{figure}{Router Quality vs. Edge Sparsity. Sweeping over $\lambda$, we fit a sequence of routers for each block.}
    \label{fig:MSEvsDegreeCurves}
  \end{minipage}\hspace{0.01\linewidth}%
  \begin{minipage}[c]{0.45\linewidth}
    \centering
    \captionof{table}{A helpful edge is one whose deletion increases the reconstruction error. We chose the most accurate router whose average out-degree
    satisfied the cap.}
    \label{tab:HelpfulEdgesTable}
    \small
    \setlength{\tabcolsep}{8pt}
    \setlength{\extrarowheight}{2pt}
    \resizebox{0.6\linewidth}{!}{%
      \begin{tabular}{@{}c|ccc@{}}
        \toprule
        \multicolumn{4}{c}{\textbf{Helpful Edges (\%)}} \\
        \midrule
        \multirow{2}{*}{\textbf{Block}}
          & \multicolumn{3}{c}{\textbf{Out-Degree Cap}} \\
          & 1 & 4 & 16 \\
        \hline
         0 & 100.0 & 99.6 & 98.2 \\
         3 & 100.0 & 98.3 & 98.3 \\
         9 &  99.8 & 98.1 & 86.8 \\
        15 & 100.0 & 96.5 & 84.2 \\
        21 & 100.0 & 99.8 & 97.9 \\
        27 & 100.0 & 97.9 & 91.3 \\
        \bottomrule
      \end{tabular}%
    }
  \end{minipage}
\end{figure}

For each block's MLP, we fit routers $A$ at several sparsity levels by sweeping the regularization parameter. To compare across MLPs with different output variances, we computed the variance-normalized MSE (NMSE) on the test set: $\sum_t \|u_t - \hat{u}_t\|^2/\sum_t \|u_t - \bar{u}_{\mathrm{test}}\|^2$. Figure~\ref{fig:MSEvsDegreeCurves} plots the NMSE against the router's average out-degree.

We tested whether an edge meaningfully contributes to the QAP reconstruction along its write direction. For edge $A_{ij} \neq 0$, at test positions $t \in T_j$ with active read $r_j(z_t) > 0$, we deleted $A_{ij}$'s contribution from the reconstruction $\hat{u}^{(-ij)}_t = \hat{u}_t - q_i A_{ij} r_j(z_t)$ and compared the difference in squared error, projected along the write direction $q_i/\|q_i\|$:
\begin{equation}\label{eq:projected_MSE}
\frac{1}{|T_j|} \sum_{t \in T_j} \left[ \inner{\frac{q_i}{\| q_i \|}}{u_t - \hat{u}^{(-ij)}_t}^2 - \inner{\frac{q_i}{\| q_i \|}}{u_t - \hat{u}_t}^2  \right]
\end{equation}
An edge $A_{ij}$ is \textbf{helpful for reconstruction} if its deletion increases test MSE along the write direction. For each block and each average out-degree cap in $\{1,4,16\}$, we selected the router with the lowest validation MSE that satisfied the cap, and measured its percentage of helpful edges (Table~\ref{tab:HelpfulEdgesTable}). We excluded edges whose read/write did not fire during training or whose read did not fire on at least 48 (0.5\%) test positions. 

From these results, \textbf{we decided to use the cap 4 routers for subsequent analyses}. Increasing the cap from 1 to 4 decreased NMSE from 0.819 to 0.722 and gave more features with multiple connections. Across the six blocks, the number of eligible reads with $\geq 2$ positive outgoing edges rose from 535 to 3,309, and the number of eligible writes with $\geq 2$ positive incoming edges rose from 514 to 4,311. Similarly, nearly all cap 4 routers' edges were helpful, while increasing the cap to 16 noticeably reduced the percentage of helpful edges.

In a separate experiment (Appendix~\ref{app:qap-comparison}), we compared QAP with transcoders and a correlation-based router, using an average out-degree cap of 4 for both routers. The transcoder and correlation-based router had NMSEs of $0.5817$ and $0.6740$ respectively, compared with $0.722$ for our $\ell_1$-router. However, reconstruction error alone can be a poor indicator of a router's utility for interpretability. For example, among the six MLPs we studied in Qwen2.5-7B, the router with the lowest reconstruction error was on average the worst predictor of intervention effects (Section~\ref{s:Generalization}).

\subsection{Predictive Power of Individual Edges}\label{ss:GlobalIntervention}
The preceding experiment established that individual edges contribute meaningfully to reconstructing the MLP output, where we deleted edges while holding the MLP output fixed. We now modify the MLP input itself and ask whether individual edges can predict the resulting change in output. We reused the selection procedure of the helpful edges experiment. For each edge $A_{ij}$ and test position $t$, we modified the MLP input $z_t$ by deleting the read contribution $z'_t = z_t - r_j(z_t) p_j$, ran $z'_t$ through the MLP, and recorded the observed change along the write direction $q_i/\|q_i\|$. We compared this change to two QAP predictors: one using just the edge and one using the entire router column. Let $r'(z_t) = r(z_t) - r_j(z_t)e_j$ where $e_j$ is the $j^{th}$ coordinate vector.
\begin{gather}
    \Delta_{\mathrm{MLP}}^{(t,ij)}
    = \inner{\frac{q_i}{\|q_i\|}}{\mathrm{MLP}(z'_t) - \mathrm{MLP}(z_t)} \label{eq:MLP_projected} \\
    \Delta_{\mathrm{QAP}}^{(t,ij)}
    =  \inner{\frac{q_i}{\|q_i\|}}{q_i A_{ij} \left[ r'_j(z_t) - r_j(z_t) \right]} = -r_j(z_t)\,\|q_i\|\,A_{ij} \label{eq:Intervention_delete} \\
    \Delta_{\mathrm{Full}}^{(t,ij)}
    =  \inner{\frac{q_i}{\|q_i\|}}{ Q A \left[ r'(z_t) - r(z_t) \right]} = -r_j(z_t)\,\inner{\frac{q_i}{\|q_i\|}}{Q A_{:j}} \label{eq:FullColumnDelta}
\end{gather}
For each edge $A_{ij}$, let $T_j$ denote the set of test positions
where read $j$ was active. Per edge, we measured the frequency that the  observed and predicted edge-only changes agreed in sign, along with the relative absolute error (RAE) of both predictors. Predicting no change
gives an RAE of 1.
\begin{equation}\label{eq:RAE}
\mathrm{RAE}_{X}^{(ij)}
=
\frac{
\sum_{t\in T_j}
\left|\Delta_{X}^{(t,ij)}-\Delta_{\mathrm{MLP}}^{(t,ij)}\right|
}{
\sum_{t\in T_j}
\left|\Delta_{\mathrm{MLP}}^{(t,ij)}\right|
} \quad , \quad X\in\{\mathrm{QAP},\mathrm{Full}\} 
\end{equation}

\begin{figure}[tbp]
  \centering
  \begin{minipage}[c]{0.52\linewidth}
    \centering
    \captionof{table}{Intervention prediction by coefficient sign, with mean (SD) over eligible edges. The fourth row reports paired differences between the edge-only and full column predictions.}
    \label{tab:intervention_by_sign}
    \footnotesize
    \setlength{\tabcolsep}{1.5pt}
    \begin{adjustbox}{max width=\linewidth}
      \begingroup%
\footnotesize%
\setlength{\tabcolsep}{3pt}%
\makeatletter%
\newcommand{\qapDivider}{%
  \hspace{-.5\arrayrulewidth}%
  \smash{\vrule width\arrayrulewidth
    height\dimexpr\ht\@arstrutbox+\belowrulesep+.5\cmidrulewidth\relax
    depth\dimexpr\dp\@arstrutbox+(\ht\@arstrutbox+\dp\@arstrutbox)*4
      +2\aboverulesep+\lightrulewidth+\belowrulesep+.5\heavyrulewidth\relax}%
  \hspace{\dimexpr\tabcolsep-.5\arrayrulewidth\relax}}%
\makeatother%
\renewcommand{\arraystretch}{1.18}%
\resizebox{\linewidth}{!}{%
\begin{tabular}{@{}lccc@{}}
\toprule
& \multicolumn{3}{c}{Edges} \\
\cmidrule(l){2-4}
Metric & Positive & Negative & \multicolumn{1}{@{\qapDivider}c@{}}{All} \\
\midrule
Edge count & 19,205 & 2,903 & 22,108 \\
Sign agreement (\%) & $92.64\,(14.52)$ & $89.79\,(21.64)$ & $92.27\,(15.67)$ \\
Edge RAE & $0.747\,(0.305)$ & $0.910\,(0.198)$ & $0.768\,(0.298)$ \\
$\mathrm{RAE}_{\mathrm{Full}} - \mathrm{RAE}_{\mathrm{QAP}}$ & $-0.129\,(0.378)$ & $-0.196\,(0.614)$ & $-0.138\,(0.417)$ \\
\bottomrule
\end{tabular}%
}%
\endgroup%
    \end{adjustbox}
  \end{minipage}\hfill%
  \begin{minipage}[c]{0.45\linewidth}
    \centering
    \includegraphics[width=\linewidth]{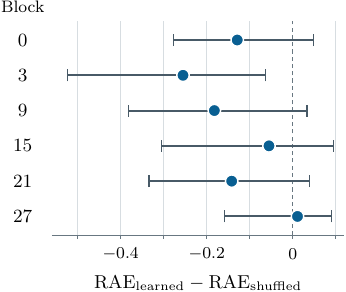}
    \captionof{figure}{Quartiles of per-edge RAE differences, between the learned router and the averaged RAE over 1,000 permuted routers.}
    \label{fig:intervention_block_RAE}
  \end{minipage}
\end{figure}

Across all 22,108 eligible edges, the mean sign agreement between the predicted and observed changes along the write direction was 92.3\% (Table~\ref{tab:intervention_by_sign}). Stratifying by sign, the mean sign agreement was 92.6\% and 89.8\% for positive and negative edges respectively, indicating that edges reliably predict both decreases and increases in the feature-projected MLP output. The mean edge RAE was 0.768, and \textbf{94.8\% of edges predicted intervention effects more accurately than predicting no change ($\boldsymbol{\mathrm{RAE} < 1}$)}. The full column prediction accounted for overlap between write directions and further reduced the mean RAE to 0.631 (a $17.9\%$ reduction). Edge and column predictors disagreed in sign on only 2.1\% of edges, suggesting that individual edges hold much of the predictive power.

We also asked whether the edges' predictive power depends on their magnitudes or just their signs. Holding the router's support and signs fixed, we independently permuted coefficient magnitudes within each block and sign, generating 1,000 permuted routers. Across all edges, the learned router achieved a mean RAE of 0.768, a 22.7\% reduction relative to the average over permuted routers (0.994). Furthermore, \textbf{in every block the learned router had lower mean RAE than all 1,000 permuted routers.} To understand this improvement's distribution, we computed paired differences between each edge's RAE and its permutation-averaged RAE. Figure~\ref{fig:intervention_block_RAE} shows that the median difference favored the learned magnitudes in 5 out of 6 blocks, with Block~27 exhibiting a slight median increase of 0.011.

Finally, we observed that an overwhelming majority (89.0\%) of examples involved writes whose SAE activations were zero both before and after intervention. Hence, we restricted our analyses to this subset (Appendix~\ref{app:qap-interventions}), with every edge having at least one such example. On this subset, we found \textbf{89.5\% of edges outperformed the zero-change predictor ($\mathrm{RAE}<1$), with a mean sign agreement of 91.1\%}. These results establish that individual edges can predict directional changes that aren't apparent from SAE activations alone.

\subsection{Coactivation of Positively Connected Features}\label{ss:Coactivation}
We next looked at high coactivation along outgoing and incoming directions in the router. \textbf{A read with high write coactivation} will tend to coactivate with multiple connected writes. For example, an input direction responding to \textit{bark} might produce an MLP output that is a  combination of \textit{tree} and \textit{dog} directions. \textbf{A write with high read coactivation} is similarly defined. For example, an output direction responding to \textit{snowboard} might preferentially activate when the MLP's input strongly projects onto both \textit{snow} and \textit{skateboard} directions.

We evaluated feature coactivation by computing the following conditional coactivation rates over the test set, sweeping over various neighbor thresholds $M \in \{1,2,4\}$:
\begin{align}
    \text{Write Coactivation Rate}  \qquad F_j(M) &= P_{test}( \geq M \text{ connected writes active} \mid \text{read $j$ active} )\\
    \text{Read Coactivation Rate} \qquad G_i(M) &= P_{test}( \geq M \text{ connected reads active} \mid \text{write $i$ active})
\end{align}
Across all blocks and all neighbor thresholds, we looked at the distribution of $F_j(M)$ over all reads $j$ that had at least $M$ outgoing edges, and similarly for $G_i(M)$ over writes $i$ with at least $M$ incoming edges. Table~\ref{tab:FanOutAggregate} records conditional coactivation rates averaged over all eligible features and blocks. At $M=2$, whenever an eligible read (write) fired, at least two of its connected writes (reads) also fired 26.0\% (21.9\%) of the time. In comparison, the unconditional coactivation rates over the same neighborhoods had ranges of 0.64\%-3.43\% for writes and 0.48\%-1.48\% for reads. In both directions, we found that connected neighbors were much likelier to fire together when their shared feature was active. This suggests that more complex routing patterns, beyond just 1-to-1 routing, are a regularly occurring phenomenon.

\begin{table}[tbp]
  \centering
  \setlength{\tabcolsep}{3pt}

  \begin{minipage}[t]{0.4\linewidth}
    \centering
    \vspace{0pt}
    \caption{Coactivation by neighbor threshold $M$, with mean (SD) averaged over blocks and eligible features.}
    \label{tab:FanOutAggregate}
    \resizebox{\linewidth}{!}{%
      \begingroup%
\ifvmode\noindent\fi%
\setlength{\tabcolsep}{2pt}%
\def\QAProws{%
  1 & \(44.7\,(24.4)\) & \(8.0\,(13.8)\) & \(43.4\,(23.0)\) & \(4.4\,(6.1)\) \\
  2 & \(26.0\,(22.9)\) & \(1.4\,(3.6)\) & \(21.9\,(19.5)\) & \(0.8\,(1.9)\) \\
  4 & \(12.5\,(19.4)\) & \(0.4\,(1.0)\) & \(4.7\,(9.4)\) & \(0.1\,(0.8)\) \\
}%
\ifdim\linewidth<42.9em%
  \resizebox{\linewidth}{!}{%
    \begin{tabular}{@{}ccc@{\hspace{8pt}}cc@{}}
      \toprule
       & \multicolumn{2}{c}{Write coactivation} & \multicolumn{2}{c}{Read coactivation} \\
      \cmidrule(lr){2-3}\cmidrule(lr){4-5}
      $M$ & \small\shortstack{Conditional\\(\%)} & \small\shortstack{Unconditional\\(\%)} & \small\shortstack{Conditional\\(\%)} & \small\shortstack{Unconditional\\(\%)} \\
      \midrule
      \QAProws
      \bottomrule
    \end{tabular}%
  }%
\else%
  \small%
  \begin{tabular*}{\linewidth}{@{\extracolsep{\fill}}ccccc@{}}
    \toprule
     & \multicolumn{2}{c}{Write coactivation} & \multicolumn{2}{c}{Read coactivation} \\
    \cmidrule(lr){2-3}\cmidrule(lr){4-5}
    $M$ & Conditional (\%) & Unconditional (\%) & Conditional (\%) & Unconditional (\%) \\
    \midrule
    \QAProws
    \bottomrule
  \end{tabular*}%
\fi%
\endgroup%
    }
  \end{minipage}\hfill%
  \begin{minipage}[t]{0.55\linewidth}
    \centering
    \vspace{0pt}
    \caption{Pairwise non-overlap. The ``Ref.'' column reports each statistic computed assuming conditional independence between the two features.}
    \label{tab:non-overlap}
    \resizebox{\linewidth}{!}{%
      \begingroup%
\ifvmode\noindent\fi%
\setlength{\tabcolsep}{2pt}%
\def\QAProws{%
  0 & \(27.9\,(24.6)\) & \(54.2\,(18.4)\) & 373 & \(38.7\,(30.3)\) & \(50.4\,(18.6)\) & 558 \\
  3 & \(38.8\,(25.7)\) & \(60.1\,(16.7)\) & 383 & \(37.5\,(28.1)\) & \(56.7\,(18.0)\) & 734 \\
  9 & \(51.8\,(21.3)\) & \(63.7\,(13.8)\) & 778 & \(44.6\,(24.4)\) & \(66.3\,(12.9)\) & 870 \\
  15 & \(49.7\,(22.6)\) & \(58.8\,(18.0)\) & 506 & \(47.7\,(26.1)\) & \(66.0\,(15.4)\) & 526 \\
  21 & \(48.2\,(22.1)\) & \(61.1\,(13.5)\) & 376 & \(46.7\,(23.8)\) & \(60.6\,(13.6)\) & 492 \\
  27 & \(29.5\,(24.8)\) & \(40.9\,(23.9)\) & 133 & \(43.3\,(31.5)\) & \(55.8\,(24.7)\) & 104 \\
  \midrule
  All blocks & \(41.0\,(25.4)\) & \(56.5\,(19.2)\) & 2,549 & \(43.1\,(27.8)\) & \(59.3\,(18.5)\) & 3,284 \\
}%
\ifdim\linewidth<42.9em%
  \resizebox{\linewidth}{!}{%
    \begin{tabular}{@{}lccr@{\hspace{8pt}}ccr@{}}
      \toprule
       & \multicolumn{3}{c}{Outgoing non-overlap $\bar{H}$ (\%)} & \multicolumn{3}{c}{Incoming non-overlap $\bar{K}$ (\%)} \\
      \cmidrule(lr){2-4}\cmidrule(lr){5-7}
      Block & Avg. & Ref. & Reads & Avg. & Ref. & Writes \\
      \midrule
      \QAProws
      \bottomrule
    \end{tabular}%
  }%
\else%
  \small%
  \begin{tabular*}{\linewidth}{@{\extracolsep{\fill}}lccrccr@{}}
    \toprule
     & \multicolumn{3}{c}{Outgoing non-overlap $\bar{H}$ (\%)} & \multicolumn{3}{c}{Incoming non-overlap $\bar{K}$ (\%)} \\
    \cmidrule(lr){2-4}\cmidrule(lr){5-7}
    Block & Avg. & Reference & Reads & Avg. & Reference & Writes \\
    \midrule
    \QAProws
    \bottomrule
  \end{tabular*}%
\fi%
\endgroup%
    }
  \end{minipage}
\end{table}

\subsection{Non-overlap in Activations of Neighbors}\label{ss:non-overlap}
We now investigate a complementary behavior: do neighbors of a common feature activate in different contexts? Consider two writes connected to a read. When the read is active, the less frequent write might always coactivate with the other or, conversely, activate without it. For each read $r_j$, we selected the two positively connected writes that most frequently coactivated with $r_j$ on the validation set. We denote these writes by $w_1^j, w_2^j$, ordered by decreasing coactivation frequency with $r_j$ on the test set. Similarly, for each write $w_i$ we selected and ordered its two neighboring reads $r_1^i, r_2^i$. For each feature, we measured the empirical probability that the more frequent neighbor was inactive, conditioned on the less frequent neighbor and common feature being active:
\begin{equation}
    H_j = P_{\mathrm{test}}(w_1^j = 0 \mid w_2^j > 0, r_j > 0)
    \qquad
    K_i = P_{\mathrm{test}}(r_1^i = 0 \mid r_2^i > 0, w_i > 0).
\end{equation}
Intuitively, these statistics measure the extent to which the two neighbors' activation patterns overlap, conditioned on their common feature being active. A value of 0 indicates that the less frequent neighbor always activates with the more frequent one, while a value of 1 indicates that they activate on entirely disjoint positions. To get reliable estimates, we required each eligible feature to activate on $\geq 48$ (0.5\%) test positions and each of its two selected neighbors to coactivate with the feature on $\geq 10$ (0.1\%) test positions.

Table~\ref{tab:non-overlap} reports block averages for each statistic. As a reference, we computed the expected non-overlap if the two neighbors' activation events were conditionally independent and report their block averages as well. Across all six blocks, we observed lower non-overlap than expected under conditional independence, indicating that neighboring features preferentially coactivate when their common feature is active. Nonetheless, their activation patterns are far from completely overlapping: on average, the less frequent neighbor activated without the other neighbor over 40\% of the time. Together, these results suggest that connected features frequently participate in both shared and distinct activation patterns.


\section{Circuit Case Studies} \label{s:CaseStudies}

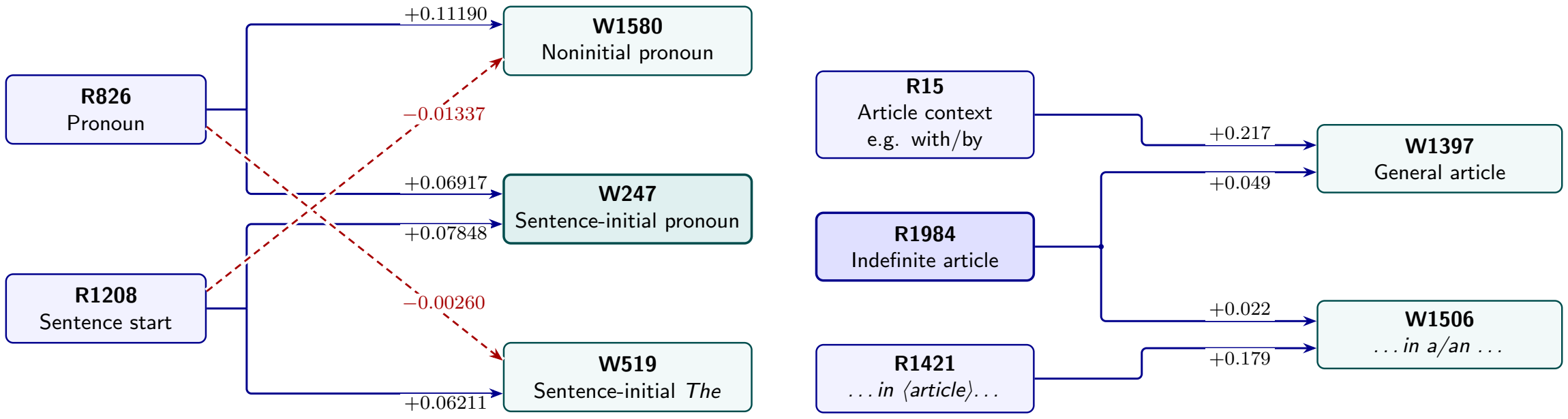
\begin{figure*}[h!]
    \centering
    \begin{subfigure}[b]{0.48\linewidth}
        \centering
        \resizebox{\linewidth}{!}{\begin{tikzpicture}[
    feature/.style={rectangle, rounded corners=3pt, line width=0.7pt,
        align=center, font=\sffamily\small, minimum height=10mm, inner sep=3pt},
    read/.style={feature, draw=blue!55!black, fill=blue!5, text width=27mm},
    write/.style={feature, draw=teal!60!black, fill=teal!5, text width=34mm},
    positive/.style={rounded corners=2pt, draw=blue!55!black, line width=0.85pt, -{Stealth[length=2mm]}},
    negative/.style={rounded corners=2pt,
        preaction={draw=white, solid, line width=2.7pt, -}, draw=red!65!black, line width=0.8pt, densely dashed,
        -{Stealth[length=2mm]}},
    weight/.style={ fill=white, inner xsep=1.5pt, inner ysep=1pt,
        font=\footnotesize}
]

\node[read] (pronoun) at (0,1.45) {\textbf{R826}\\Pronoun};
\node[read] (start) at (0,-1.45) {\textbf{R1208}\\Sentence start};

\node[write] (pronounwrite) at (7.6,2.45) {\textbf{W1580}\\Noninitial pronoun};
\node[write, fill=teal!12, line width=1pt] (shared) at (7.6,0)
    {\textbf{W247}\\Sentence-initial pronoun};
\node[write] (startwrite) at (7.6,-2.45) {\textbf{W519}\\ Sentence-initial \textit{The}};

\coordinate (p) at (2.05,1.45);
\coordinate (s) at (2.05,-1.45);
\draw[blue!55!black, line width=0.85pt] (pronoun.east) -- (p);
\draw[blue!55!black, line width=0.85pt] (start.east) -- (s);

\draw[positive] (p) |- ([yshift=2.4mm]pronounwrite.west);
\draw[positive] (p) |- ([yshift=2.2mm]shared.west);
\draw[positive] (s) |- ([yshift=-2.2mm]shared.west);
\draw[positive] (s) |- ([yshift=-2.4mm]startwrite.west);

\draw[negative]
    ([yshift=-2.5mm]pronoun.east) --
    node[weight, pos=0.80, above, text=red!65!black] {$-0.00260$}
    ([yshift=2.4mm]startwrite.west);

\draw[negative]
    ([yshift=2.5mm]start.east) --
    node[weight, pos=0.80, below, text=red!65!black] {$-0.01337$}
    ([yshift=-2.4mm]pronounwrite.west);
    
\node[weight, above] at (4.95,2.69) {$+0.11190$};
\node[weight, above] at (4.95,0.22) {$+0.06917$};
\node[weight, below] at (4.95,-0.22) {$+0.07848$};
\node[weight, below] at (4.95,-2.69) {$+0.06211$};
\end{tikzpicture}%
}
        \caption{Block 3: pronoun and sentence start}
        \label{fig:pronoun-start-circuit}
    \end{subfigure}\hfill%
    \begin{subfigure}[b]{0.48\linewidth}
        \centering
        \resizebox{\linewidth}{!}{
\begin{tikzpicture}[
  feature/.style={rectangle, rounded corners=3pt, line width=.7pt,
    align=center, font=\sffamily\small, minimum height=10mm, inner sep=3pt},
  read/.style={feature, draw=blue!55!black, fill=blue!5, text width=30mm},
  write/.style={feature, draw=teal!60!black, fill=teal!5, text width=34mm},
  positive/.style={rounded corners=2pt, draw=blue!55!black,
    line width=.85pt, -{Stealth[length=2mm]}},
  weight/.style={font=\footnotesize, inner sep=1.5pt, fill=white}
]

\node[read] (r15) at (0,1.95)
  {\textbf{R15}\\Article context\\ e.g. with/by};
\node[read,fill=blue!12,line width=1pt] (r1984) at (0,0)
  {\textbf{R1984}\\Indefinite article};
\node[read] (r1421) at (0,-1.95)
  {\textbf{R1421}\\ \textit{\ldots in \textlangle article\textrangle \ldots} };

\node[write] (w1397) at (7.6,1.3)
  {\textbf{W1397}\\General article};
\node[write] (w1506) at (7.6,-1.3)
  {\textbf{W1506}\\\emph{\ldots in a/an \ldots}};

\coordinate (fork) at (2.6,0);
\draw[draw=blue!55!black,line width=.85pt] (r1984.east) -- (fork);
\draw[positive] (fork) |- ([yshift=-2mm]w1397.west);
\draw[positive] (fork) |- ([yshift= 2mm]w1506.west);
\fill[blue!55!black] (fork) circle[radius=1.1pt];

\draw[positive] (r15.east) -- (3.2,1.95) |- ([yshift=2mm]w1397.west);
\draw[positive] (r1421.east) -- (3.2,-1.95) |- ([yshift=-2mm]w1506.west);
\node[weight,above] at (4.65,1.5) {$+0.217$};
\node[weight,below] at (4.65,1.1) {$+0.049$};
\node[weight,above] at (4.65,-1.1) {$+0.022$};
\node[weight,below] at (4.65,-1.5) {$+0.179$};
\end{tikzpicture}%
}
        \caption{Block 9: article and preposition}
        \label{fig:article-preposition-circuit}
    \end{subfigure}
    \caption{Two identified circuits within the sparse routers.}
    \label{fig:case-study-circuits}
\end{figure*}

\subsection{Pronoun and Sentence Start: Semantic Composition}\label{ss:CaseStudy_A}
We identified a pronoun-and-sentence-start circuit in Block 3 exhibiting semantic composition and suggesting crossed inhibition (Figure \ref{fig:pronoun-start-circuit}). Two reads, \textit{pronoun} and \textit{sentence-start}, positively connect to a common \textit{sentence-initial-pronoun} write that combines their semantic content. Each read also positively routes to a specialized write: \textit{pronoun} to \textit{noninitial-pronoun}, and \textit{sentence-start} to \textit{sentence-initial-``The''}. Each read also negatively connects to the other's specialized write, with their semantic contents being largely contradictory: if the current position is a noninitial pronoun, it cannot also be the sentence start; similarly, ``The'' is not a pronoun. 

We stratified token positions in the test set according to both reads' activation configuration, and for every configuration we looked at the activation frequencies of the three writes. The results of Table~\ref{tab:CaseStudyA_conditionalfiring} support our circuit interpretation: when a single read is active, its own specialized write has activation rates (51.3\% and 39.1\%) notably above the neither-active baseline, while the other read's specialized write (2.6\% and 1.9\%) is barely above baseline. When both reads are active, the activation frequency of \textit{sentence-initial-pronoun} jumps to 96.1\%, compared to a maximum of 38.2\% over the other three configurations.

We also studied the circuit through interventions along read directions. First, we constructed 24 prompt families designed to elicit specific read configurations\footnote{In some cases, two prompts were dropped since they did not elicit the correct configuration}. Example snippets include ``...because \underline{he}'', ``...because \underline{a}'', ``...lantern. \underline{The}'', ``...lantern. \underline{He}'' where the underline denotes the position where the intervention took place. For each circuit read $j$, we either deleted or added its direction from the MLP's input $z$: $z_{del} = z - r_j(z)p_j$ or $z_{add} = z + \alpha_j p_j$ where $\alpha_j$ is the 75th percentile of read $j$'s positive activations over the validation set. Following the procedure of Section~\ref{ss:GlobalIntervention}, we ran the modified input through the MLP and measured the projected change along each circuit write's direction (equation \ref{eq:MLP_projected}).

Table~\ref{tab:CaseStudyA_interventions} reports the intervention effect IQRs from these reads as well as from matched controls, which were other reads with similar activation rates and low cosine similarity. The topmost pair of rows shows that removing either read reduced the MLP output along the shared write's direction (semantic composition), while the middle pair shows that removing a read also reduced the output along its specialized write's direction. The bottommost pair shows that adding either read consistently decreased the MLP output along the other's specialized write direction (crossed inhibition), although these effects were smaller and less specific (Appendix~\ref{app:qap-pronoun}). Interestingly, \textbf{many interventions changed the MLP output along write directions without changing the activation statuses of any of the three writes}. For example, deleting the \textit{sentence-start} read (second row) and adding it (sixth row) left all three activation statuses unchanged in 24/24 and 20/22 passages respectively. In particular, \textit{sentence-initial-pronoun} remained inactive in all 24 passages after deletion (row 2), despite a median projected change of \(-2.20\) versus QAP's prediction of \(-1.56\). Together, these findings support our circuit interpretation of semantic composition and illustrate how QAP can identify directional contributions that are not readily apparent from SAE activations alone.

\begin{table}[tbp]
  \centering
  \setlength{\tabcolsep}{3pt}

  \begin{minipage}[t]{0.45\linewidth}
    \vspace{0pt}
    \caption{Semantic Compositions. Stratifying test positions by the circuit reads' configuration, we report the conditional activation rates for each write.}
    \label{tab:CaseStudyA_conditionalfiring}
  \end{minipage}\hfill%
  \begin{minipage}[t]{0.53\linewidth}
    \vspace{0pt}
    \caption{Effects of read interventions. We added or removed a read's contribution to the input and recomputed the MLP output, recording the output change projected along a write's direction.}
    \label{tab:CaseStudyA_interventions}
  \end{minipage}

  \par\nointerlineskip

  \begin{minipage}[t]{0.45\linewidth}
    \centering
    \vspace{0pt}
    \resizebox{\linewidth}{!}{%
      \begin{tabular}{@{}lrccc@{}}
        \toprule
        \multirow{2}{*}{\shortstack[l]{Read\\configuration}}
          & \multirow{2}{*}{Positions}
          & W247 (\%) & W1580 (\%) & W519 (\%) \\
          & & {\footnotesize \shortstack{Initial\\pronoun}}
            & {\footnotesize \shortstack{Noninitial\\pronoun}}
            & {\footnotesize \shortstack{Initial\\``The''}} \\
        \midrule
        Neither      & 9,001 &  0.8 &  0.9 &  1.7 \\
        Pronoun only &   228 & 38.2 & 51.3 &  2.6 \\
        Starter only &   320 & 23.1 &  1.9 & 39.1 \\
        Both         &    51 & 96.1 & 39.2 & 17.6 \\
        \bottomrule
      \end{tabular}%
    }
  \end{minipage}\hfill%
  \begin{minipage}[t]{0.53\linewidth}
    \centering
    \vspace{0pt}
    \resizebox{\linewidth}{!}{%
      \begin{tabular}{@{}llccc@{}}
        \toprule
        \shortstack[l]{Read\\intervention}
          & \shortstack[l]{Measured\\write}
          & \shortstack{Intervention\\IQR}
          & \shortstack{Matched control\\IQR}
          & \shortstack{ \# Decrease / \\ \# Passages} \\
        \midrule
        Delete Pronoun & Sentence-initial  & $[-3.48,-3.17]$ & $[-0.20,-0.13]$ & 22/22 \\
        Delete Starter & Sentence-initial  & $[-2.27,-2.09]$ & $[+0.02,+0.07]$ & 24/24 \\
        \midrule
        Delete Pronoun & Noninitial-pronoun & $[-5.23,-4.84]$ & $[-0.26,-0.13]$ & 22/22 \\
        Delete Starter & Initial-``The''  & $[-1.63,-1.41]$ & $[-0.03,+0.00]$ & 24/24 \\
        \midrule
        Add Pronoun    & Initial-``The''  & $[-0.44,-0.32]$ & $[-0.18,-0.13]$ & 24/24 \\
        Add Starter    & Noninitial-pronoun & $[-0.35,-0.27]$ & $[-0.02,+0.01]$ & 22/22 \\
        \bottomrule
      \end{tabular}%
    }
  \end{minipage}
\end{table}

\subsection{Article and Preposition: Context-Dependent Reinforcement}\label{ss:CaseStudy_B}
We also identified an article-and-preposition circuit in Block 9 exhibiting context-dependent write activation (Figure \ref{fig:article-preposition-circuit}). The \textit{indefinite article} read positively connects to two writes: \textit{general article} and one responding to the phrases ``\textit{\ldots in a/an\ldots}''. Both writes are plausible given the read's information: general articles subsume indefinite articles, and the phrases ``\ldots in a/an\ldots'' contain an indefinite article. To clarify this ambiguity, two other reads provide additional context: \textit{article-context} and a read responding to the phrase ``\ldots in \textlangle article\textrangle\ldots''. Combining either context with an indefinite article resolves unambiguously to one of the writes' semantic meanings. This circuit exemplifies context-dependent reinforcement: even though \textit{indefinite-article} is connected to two writes, each contextual read preferentially reinforces its associated write direction.

\begin{figure}[h!]
    \centering
    \begin{subfigure}[c]{0.4\linewidth}
        \centering
        \includegraphics[width=\linewidth]
            {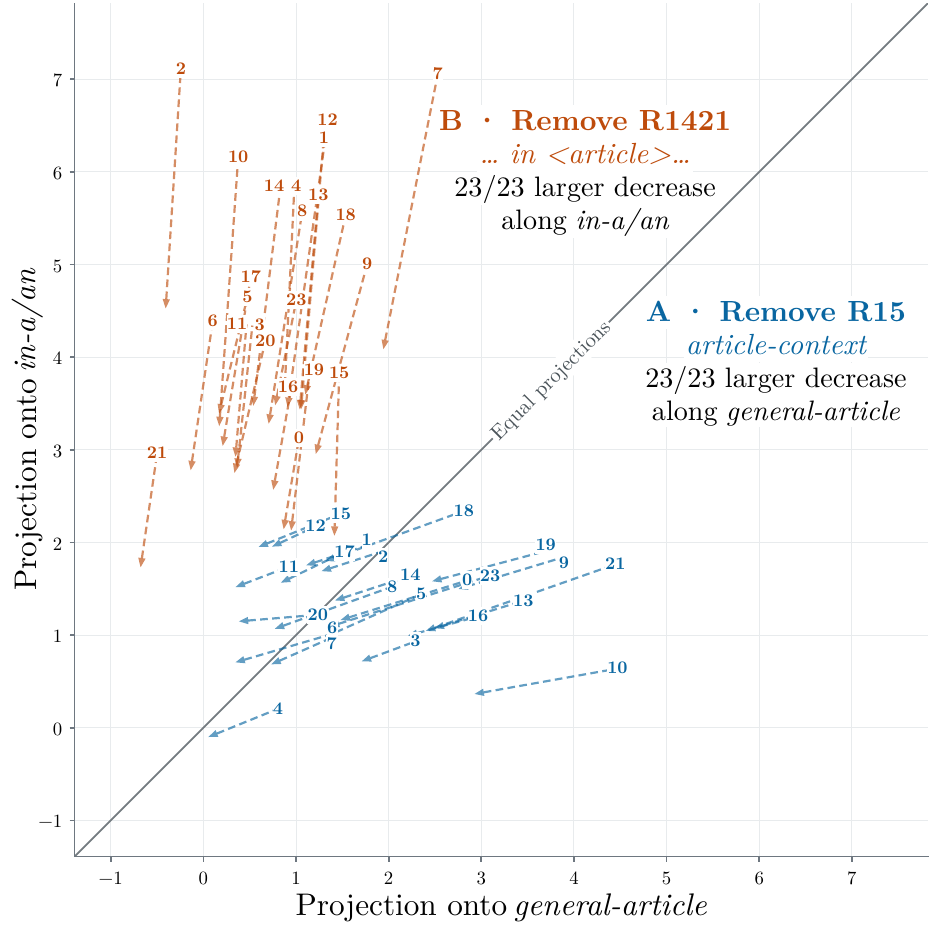}
        \caption{Contextual read interventions.}
        \label{fig:CaseStudyB_intervention}
    \end{subfigure}\hfill
    \begin{subfigure}[c]{0.45\linewidth}
        \centering
        \includegraphics[width=\linewidth]
            {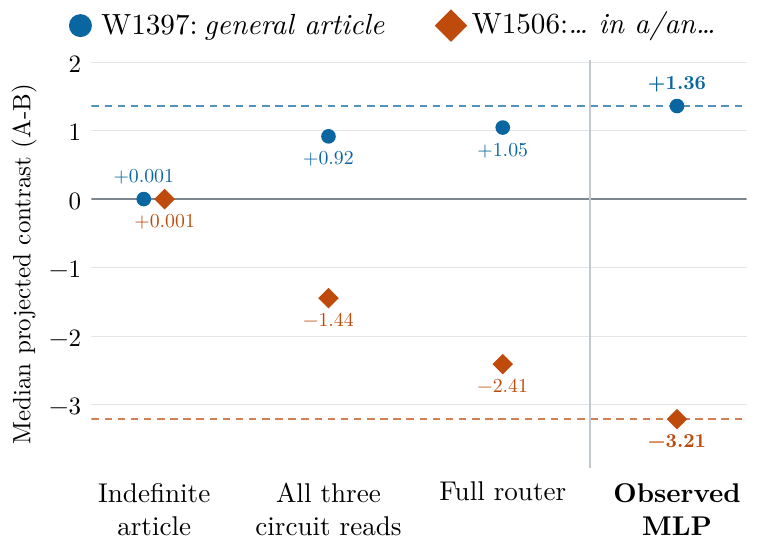}
        \caption{Prediction by method.}
        \label{fig:CaseStudyB_prediction}
    \end{subfigure}
    \caption{\subref{fig:CaseStudyB_intervention} Each arrow points from original to intervened MLP output. Arrow colors indicate which intervention and numbers index the pairs. \subref{fig:CaseStudyB_prediction} Median difference in passage predictions using \textit{indefinite-article}, the three circuit reads, and full router, compared with observed MLP differences.}
    \label{fig:CaseStudyB}
\end{figure}

\textbf{To assess whether the learned circuit generalizes beyond the training corpus, we sampled 128-token passages from the Gutenberg corpus~\citep{gutenberg} for evaluation}. We identified 23 pairs of passages A/B ending in an indefinite article, matched on \textit{indefinite-article}'s activation strength. In passage A, an indefinite article follows a preposition
from a prespecified list excluding ``in'', and in passage B an indefinite article follows ``in''. We required exactly one of the two contextual reads to be active in each passage, as illustrated by the following matched pair:
\begin{alignat*}{2}
    &\mathrm{A}: \text{``\ldots prevented by \underline{a}''}
    &\qquad \text{\textit{article-context} and }
    &\text{\textit{indefinite-article} active}\\
    &\mathrm{B}: \text{``\ldots standing in \underline{a}''}
    &\qquad \text{\textit{in-article} and }
    &\text{\textit{indefinite-article} active}
\end{alignat*}
The circuit predicts that each contextual read preferentially reinforces its corresponding write direction. Removing its contribution should therefore decrease the MLP output's projection along this direction more than the other. Following Equation~\ref{eq:MLP_projected}, we removed the \textit{article-context} contribution in A and the \textit{in-article} contribution in B, ran the modified inputs through the MLP, and projected the resulting MLP outputs onto both write directions. As shown in Figure~\ref{fig:CaseStudyB_intervention}, in all 23 pairs, deleting the contextual read's contribution produced a larger decrease along the preferred write direction for both passage types.

We next tested how well the circuit explains differences in MLP outputs between matched passages. For a subset of reads $S$, the restricted prediction is $\hat{u}_S = b + \sum_{j \in S} QA_{:j}r_j$. For each write direction $q$, we computed the predicted between-passage difference $\inner{q/\|q\|}{\hat{u}_S^A-\hat{u}_S^B}$ using three subsets: \textit{indefinite-article} read only, all three circuit reads, and the full router. As expected from matching activation strengths, the \textit{indefinite-article} read alone predicted negligible differences between passages (Figure~\ref{fig:CaseStudyB_prediction}). Adding back the two contextual reads captured $63\%$ and $57\%$ of the full router's reduction in median absolute error relative to using only \textit{indefinite-article}, for \textit{general-article} and \textit{in-a/an} respectively.

\textbf{As in the other circuit, we found QAP correctly predicts changes along write directions when the underlying SAE activations do not change}. Over the same passage pairs, we removed the input contribution of the common read, \textit{indefinite-article}, and compared the predicted QAP change against the observed MLP change. In 20/23 A passages, the \textit{in-a/an} write remained inactive before and after the intervention. Nevertheless, QAP correctly predicted a decrease along its direction in all 20 inactive cases (median predicted change of $-0.27$ versus observed $-0.37$). Similarly, the \textit{general-article} write remained inactive in 22/23 B passages, with QAP correctly predicting a decrease along its direction in all 22 inactive cases ($-0.43$ versus $-0.48$).

\section{Generalization Across Model Families and Scales}\label{s:Generalization}
To investigate whether the routing characteristics observed in Qwen2.5-1.5B generalize across model families and sizes, we repeated our analyses on Gemma 3 1B \citep{gemma} and Qwen2.5-7B \citep{qwen}. For each model, we trained independent SAEs and routers at six blocks of corresponding depths, with the same Top-16 sparsity and out-degree cap of 4 respectively. Table~\ref{tab:generalization} summarizes the results.

\paragraph{Gemma 3 1B.} We observed comparable coactivation and non-overlap to Qwen2.5-1.5B, with lower NMSE (.5673 vs. .7225). Individual edges achieved 95.8\% mean sign agreement, with 97.7\% outperforming the zero-change predictor. In Appendix \ref{app:qap-gemma~circuit}, we present a how-and-what circuit exhibiting incoming non-overlap: a write connects to two reads that activate in separate contexts.

\paragraph{Qwen2.5-7B.} To maintain a similar dictionary-to-dimension ratio, we increased the SAE dictionary size from 2,048 to 4,800. However, with the Top-16 budget fixed, the percentage of reads (writes) meeting the 48-activation minimum fell from 69.6\% (64.5\%) in Qwen2.5-1.5B to 15.7\% (11.2\%). Hence, we expanded the test set to 22,500 positions by sampling additional positions from the same test passages, increasing the percentage of eligible reads (writes) to 61.0\% (46.5\%). On the expanded test set, individual edges achieved 89.0\% mean sign agreement, with 89.8\% outperforming the zero-change predictor. Block~3 was a notable exception (Appendix~\ref{app:qap-generalization}). Despite achieving the lowest NMSE (.1702) among the six blocks, only 49.8\% of its edges were helpful for reconstruction. Furthermore, its edges achieved only 42.2\% mean sign agreement with a mean RAE of 4.646. Excluding Block~3 drops the mean edge RAE from .948 to .769, nearly identical to that of Qwen2.5-1.5B (.768). This highlights the distinction between a router's reconstruction error and its utility for predicting MLP behavior. \textbf{Across the three models, individual routing edges outperformed the zero-change predictor on average in 17 of the 18 MLPs}, with Block~3 of Qwen2.5-7B being the sole exception.

\begin{table}[h!]
    \centering
    \caption{Sparse routing in Gemma 3 1B and Qwen2.5-7B, by mean (SD). We use $M=2$ for coactivation and non-overlap statistics. We reran analyses for Qwen2.5-7B on an expanded test, to maintain similar percentages of eligible features.}
    \begingroup%
\footnotesize%
\setlength{\tabcolsep}{3pt}%
\renewcommand{\arraystretch}{1.22}%
\def\qapModels#1{%
\begin{tabular}{@{}lccccccccc@{}}
\toprule
 &  &  & \multicolumn{2}{c}{Coactivation} & \multicolumn{2}{c}{Non-overlap} & \multicolumn{3}{c}{Intervention} \\
\cmidrule(lr){4-5}\cmidrule(lr){6-7}\cmidrule(lr){8-10}
Model & NMSE & \shortstack{Helpful\\edges (\%)} & Read (\%) & Write (\%) & Incoming & Outgoing & \shortstack{Sign\\agreement (\%)} & \shortstack{Edge\\RAE} & \shortstack{Edges with\\RAE $< 1$ (\%)} \\
\midrule
Qwen2.5-1.5B & 0.722 & 98.1 & \(21.9\,(19.5)\) & \(26.0\,(22.9)\) & \(0.431\,(0.278)\) & \(0.410\,(0.254)\) & 92.3 & 0.768 & 94.8 \\
Gemma 3 1B & 0.567 & 98.9 & \(25.5\,(20.6)\) & \(30.2\,(26.3)\) & \(0.426\,(0.307)\) & \(0.349\,(0.267)\) & 95.8 & 0.803 & 97.7 \\
Qwen2.5-7B & 0.627 & 92.7 & \(20.4\,(21.4)\) & \(24.5\,(26.3)\) & \(0.417\,(0.315)\) & \(0.319\,(0.269)\) & 88.3 & 0.869 & 89.9 \\
Qwen2.5-7B expanded & 0.615 & 93.8 & \(15.0\,(18.2)\) & \(17.6\,(22.1)\) & \(0.442\,(0.306)\) & \(0.344\,(0.277)\) & 89.0 & 0.948 & 89.8 \\
\bottomrule
#1%
\end{tabular}%
}%
\sbox0{\qapModels{}}%
\edef\qapBase{\the\dimexpr\belowbottomsep+.5\heavyrulewidth\relax}%
\edef\qapHeight{\the\dimexpr\ht0+\dp0-\qapBase-\abovetopsep-.5\heavyrulewidth\relax}%
\def\qapStroke{\vrule width\arrayrulewidth height\qapHeight depth0pt}%
\def\qapRule#1{\hfill\makebox[0pt]{\raisebox{\qapBase}[0pt][0pt]{#1}}}%
\def\qapDividers{%
  \omit\qapRule{\qapStroke\kern\doublerulesep\qapStroke}%
  &\omit&\omit\qapRule{\qapStroke}%
  &\omit&\omit\qapRule{\qapStroke}%
  &\omit&\omit\qapRule{\qapStroke}%
  &\omit&\omit&\omit\cr
}%
\resizebox{\linewidth}{!}{\qapModels{\qapDividers}}%
\endgroup%

    \label{tab:generalization}
\end{table}

\section{Related Work}
\label{sec:related}

\paragraph{Sparse features and feature flow.}
Sparse autoencoders (SAEs) decompose language model activations into interpretable features \citep{bricken,cunningham,gao}, and several works investigate how these features evolve across layers. Balcells et al.~\citep{balcells} identify features that persist, emerge, or disappear across layers using activation statistics, including examples resembling logical combinations of earlier features. Laptev et al.~\citep{laptev} construct feature-flow graphs using cosine similarities between feature directions in consecutive layers. We investigate how features combine within individual MLPs by fitting a sparse linear map between independently learned input and output feature dictionaries.

\paragraph{Transcoders and key-value approximations.}
Transcoders approximate the MLP output by jointly learning sparse features, each associated with an input and output direction \citep{dunefsky}. QAP admits the same additive form by collapsing $D=QA$ into a single decoder. However, expressing
each decoder vector $d_j=\sum_i A_{ij}q_i$ as a combination of existing dictionary elements exposes a useful semantic decomposition. Our intervention experiments demonstrate that individual coefficients in this decomposition have predictive power, and our case studies show how retaining this decomposition helps interpret additive combinations of routing patterns. Moreover, QAP can be applied to existing, independently learned and interpreted feature dictionaries.

\paragraph{Sparse computation between features.}
Jacobian SAEs \citep{farnik} jointly learn input and output dictionaries while encouraging sparsity in the Jacobian connecting their feature activations. They demonstrate that the Jacobian's individual entries accurately predict changes in output feature activations under input interventions. We find that even a static routing matrix learned between fixed dictionaries can predict intervention effects across inputs. CircuitLasso \citep{yin} also uses sparse regression to identify
relationships between model components, including SAE features, by predicting their activations from those of preceding components. QAP instead fits the MLP output directly, allowing us to investigate changes along feature directions even when the corresponding SAE activations remain zero.

\paragraph{Circuit discovery and interventions.}
Circuit discovery methods identify connections contributing to particular model behaviors \citep{conmy,marks} or trace computations for individual prompts \citep{ameisen}. Cunningham et al.~\citep{cunningham} discover circuits by ablating features and measuring their effects on the activations of subsequent features. In QAP, we learn connections from observational data and use interventions to test their predictions. Ameisen et al.~\citep{ameisen} similarly validate predictions through interventions, deriving influence scores from prompt-specific attribution graphs to estimate the magnitude of changes in downstream feature activations. QAP learns a single sparse graph for each MLP, whose individual coefficients help predict both the sign and magnitude of intervention effects. We identify candidate circuits by examining this graph and the semantics of its connected features.

\section{Conclusion}
We introduced QAP to investigate how interpretable features combine across an MLP. Although the router is trained solely to reconstruct MLP outputs, its individual edges help predict intervention effects along feature directions, even when the corresponding activations remain zero. We find similar many-to-many routing patterns across model families and scales. Our main case studies illustrate how routing patterns can combine additively to produce more complex behaviors, such as semantic composition and context-dependent reinforcement, even though the routing weights remain fixed across inputs.

\paragraph{Limitations}
Our router is a linear description of feature combination and cannot capture nonlinear feature interactions. Although we demonstrate its utility for identifying circuits and predicting intervention effects, QAP only explains a modest fraction of the MLP's output variance (Section~\ref{ss:Accuracy_vs_Sparsity}). The learned connections are specific to the feature dictionaries used, and their stability across different dictionaries remains to be investigated. Since write features are nonorthogonal, edges can contribute to other feature directions beyond their associated write (Appendix~\ref{app:qap-gemma~circuit}). Finally, our analysis is confined to individual MLPs. How these routing relationships interact with the residual stream, attention mechanisms and subsequent layers to produce model behavior remains an open question.

\paragraph{Concluding Hypotheses}
We conclude with some hypotheses about neural computation that motivated QAP. Dictionary learning assumes that hidden vectors can be described as sparse linear combinations of interpretable features reflecting their semantic composition. Interestingly, the geometry of learned feature dictionaries also reflects semantic relationships, with similar concepts tending to have high cosine similarity \citep{templeton2024scaling,li2025geometry}. Although a $d$-dimensional space can contain at most $d$ orthogonal directions, relaxing to approximate orthogonality allows for exponentially many directions in $d$ \citep{johnson1984extensions}. This provides a geometric basis for representing a large number of concepts in superposition \citep{elhage2022superposition}, beyond what the dimension of the hidden space would suggest. Taking superposition one step further, models may also perform computations in superposition. Indeed, \citet{hanni2024mathematical} demonstrate that neural networks can emulate sparse Boolean circuits of much greater width than their hidden dimension, while representing both inputs and outputs in superposition. Motivated by these observations, we make the following hypotheses about neural computation:
\begin{enumerate}
    \item Every hidden space is associated with an idealized metric space of semantic concepts $(\Con,\rho)$, and the model implicitly learns an injective approximate isometry $\Phi: \Con \rightarrow \R^d$.
    \item During computation, every hidden vector $z$ is associated with a sparse vector $x_z \in \R^\Con$ representing an idealized mixture of concepts.\footnote{Not every
    $x \in \R^\Con$ needs to correspond to a realizable example.} Extending $\Phi$ linearly, we have $\Phi(x_z) = z$.
    \item Each unit of computation (e.g., an MLP or transformer block) corresponds to an idealized map between concept spaces
    $f: \R^{\Con_{in}} \rightarrow \R^{\Con_{out}}$.

    \item The model approximates the idealized computation $f$
    through its internal computation $\hat{f}$:
    \[
        \hat{f}(\Phi_{in}(x_z)) \approx \Phi_{out}(f(x_z)).
    \]
\end{enumerate}
From this perspective, we interpret the dictionaries $P$ and $Q$ as approximations to the concept embeddings $\Phi_{in}$ and $\Phi_{out}$ respectively, with the read activations $r(z)$ approximating the underlying semantic mixture $x_z$. QAP approximates the model's internal computation $\hat{f}$, in this case an MLP. We interpret the router $A$ itself as a sparse linear approximation to the idealized computation $f$ between concept spaces. The additive combinations of routing patterns observed in our case studies reflect how models may perform multiple computations in superposition on hidden vectors that themselves represent superpositions of concepts.

\bibliographystyle{unsrtnat}
\bibliography{refs}

@article{bricken,
  author = {Bricken, Trenton and Templeton, Adly and Batson, Joshua and Chen, Brian and Jermyn, Adam and Conerly, Tom and Turner, Nicholas L. and Anil, Cem and Denison, Carson and Askell, Amanda and Lasenby, Robert and Wu, Yifan and Kravec, Shauna and Schiefer, Nicholas and Maxwell, Tim and Joseph, Nicholas and Tamkin, Alex and Nguyen, Karina and McLean, Brayden and Burke, Josiah E. and Hume, Tristan and Carter, Shan and Henighan, Tom and Olah, Chris},
  title = {Towards Monosemanticity: Decomposing Language Models with Dictionary Learning},
  year = {2023},
  journal = {Transformer Circuits Thread},
  url = {https://transformer-circuits.pub/2023/monosemantic-features/index.html}
}

@inproceedings{cunningham,
  author = {Cunningham, Hoagy and Ewart, Aidan and Riggs, Logan and Huben, Robert and Sharkey, Lee},
  title = {Sparse Autoencoders Find Highly Interpretable Features in Language Models},
  booktitle = {International Conference on Learning Representations},
  year = {2024},
  url = {https://openreview.net/forum?id=F76bwRSLeK}
}

@inproceedings{gao,
  author = {Gao, Leo and {Dupr{\'e} la Tour}, Tom and Tillman, Henk and Goh, Gabriel and Troll, Rajan and Radford, Alec and Sutskever, Ilya and Leike, Jan and Wu, Jeffrey},
  title = {Scaling and Evaluating Sparse Autoencoders},
  year = {2025},
  booktitle = {International Conference on Learning Representations},
  url = {https://openreview.net/forum?id=tcsZt9ZNKD}
}

@article{balcells,
  author = {Balcells, Daniel and Lerner, Benjamin and Oesterle, Michael and Ucar, Ediz and Heimersheim, Stefan},
  title = {Evolution of {SAE} Features Across Layers in {LLMs}},
  year = {2024},
  journal = {arXiv preprint arXiv:2410.08869},
  url = {https://arxiv.org/abs/2410.08869}
}

@inproceedings{laptev,
  author = {Laptev, Daniil and Balagansky, Nikita and Aksenov, Yaroslav and Gavrilov, Daniil},
  title = {Analyze Feature Flow to Enhance Interpretation and Steering in Language Models},
  booktitle = {Proceedings of the 42nd International Conference on Machine Learning},
  year = {2025},
  volume = {267},
  series = {Proceedings of Machine Learning Research},
  pages = {32593--32616},
  url = {https://proceedings.mlr.press/v267/laptev25a.html}
}

@inproceedings{dunefsky,
  author = {Dunefsky, Jacob and Chlenski, Philippe and Nanda, Neel},
  title = {Transcoders Find Interpretable {LLM} Feature Circuits},
  booktitle = {Advances in Neural Information Processing Systems},
  year = {2024},
  url = {https://arxiv.org/abs/2406.11944}
}

@inproceedings{farnik,
  author = {Farnik, Lucy and Lawson, Tim and Houghton, Conor and Aitchison, Laurence},
  title = {Jacobian Sparse Autoencoders: Sparsify Computations, Not Just Activations},
  booktitle = {Proceedings of the 42nd International Conference on Machine Learning},
  year = {2025},
  volume = {267},
  pages = {16178--16236},
  series = {Proceedings of Machine Learning Research},
  url = {https://proceedings.mlr.press/v267/farnik25a.html}
}

@inproceedings{yin,
    title = "Scalable Circuit Learning for Interpreting Large Language Models",
    author = "Yin, Naiyu  and
      Wei, Dennis  and
      Gao, Tian  and
      Dhurandhar, Amit  and
      Natesan Ramamurthy, Karthikeyan  and
      Yu, Yue",
    editor = "Lee, Hung-Yi  and
      Dev, Sunipa  and
      Li, Junyi Jessy  and
      Elliott, Desmond",
    booktitle = "Proceedings of the 2026 Conference on Empirical Methods in Natural Language Processing",
    month = oct,
    year = "2026",
    address = "Budapest, Hungary",
    publisher = "Association for Computational Linguistics",
    url = "https://aclanthology.org/2026.emnlp-main.1812/",
    doi = "10.18653/2026.emnlp-main.1812",
    pages = "41296--41315",
    ISBN = "979-8-89176-459-0",
}

@inproceedings{conmy,
  author = {Conmy, Arthur and Mavor-Parker, Augustine and Lynch, Aengus and Heimersheim, Stefan and Garriga-Alonso, Adri{\`a}},
  title = {Towards Automated Circuit Discovery for Mechanistic Interpretability},
  year = {2023},
  booktitle = {Advances in Neural Information Processing Systems},
  volume = {36},
  url = {https://arxiv.org/abs/2304.14997}
}

@inproceedings{marks,
  author = {Marks, Samuel and Rager, Can and Michaud, Eric J. and Belinkov, Yonatan and Bau, David and Mueller, Aaron},
  title = {Sparse Feature Circuits: Discovering and Editing Interpretable Causal Graphs in Language Models},
  booktitle = {International Conference on Learning Representations},
  year = {2025},
  url = {https://arxiv.org/abs/2403.19647}
}

@article{ameisen,
  author = {Ameisen, Emmanuel and Lindsey, Jack and Pearce, Adam and Gurnee, Wes and Turner, Nicholas L. and Chen, Brian and Citro, Craig and Abrahams, David and Carter, Shan and Hosmer, Basil and Marcus, Jonathan and Sklar, Michael and Templeton, Adly and Bricken, Trenton and McDougall, Callum and Cunningham, Hoagy and Henighan, Thomas and Jermyn, Adam and Jones, Andy and Persic, Andrew and Qi, Zhenyi and Thompson, T. Ben and Zimmerman, Sam and Rivoire, Kelley and Conerly, Thomas and Olah, Chris and Batson, Joshua},
  title = {Circuit Tracing: Revealing Computational Graphs in Language Models},
  year = {2025},
  journal = {Transformer Circuits Thread},
  url = {https://transformer-circuits.pub/2025/attribution-graphs/methods.html}
}

@article{qwen,
  author = {{Qwen Team}},
  title = {{Qwen2.5} Technical Report},
  year = {2024},
  journal = {arXiv preprint arXiv:2412.15115},
  url = {https://arxiv.org/abs/2412.15115}
}

@article{gemma,
  author = {{Gemma Team}},
  title = {{Gemma 3} Technical Report},
  year = {2025},
  journal = {arXiv preprint arXiv:2503.19786},
  url = {https://arxiv.org/abs/2503.19786}
}

@manual{brown,
  author = {Francis, W. Nelson and Ku{\v{c}}era, Henry},
  title = {Manual of Information to Accompany {A Standard Corpus of Present-Day Edited American English, for Use with Digital Computers}},
  year = {1964},
  organization = {Department of Linguistics, Brown University},
  address = {Providence, RI},
  note = {Revised 1971 and 1979},
  url = {https://varieng.helsinki.fi/CoRD/corpora/BROWN/}
}

@book{nltk,
  author = {Bird, Steven and Klein, Ewan and Loper, Edward},
  title = {Natural Language Processing with {Python}: Analyzing Text with the {Natural Language Toolkit}},
  year = {2009},
  publisher = {O'Reilly Media},
  url = {https://www.nltk.org/book/ch02.html}
}

@misc{gutenberg,
  author = {{Project Gutenberg}},
  title = {{Project Gutenberg} Digital Library},
  year = {n.d.},
  howpublished = {Electronic text collection},
  url = {https://www.gutenberg.org/}
}

@article{olshausen1996,
  author = {Olshausen, Bruno A. and Field, David J.},
  title = {Emergence of Simple-Cell Receptive Field Properties
           by Learning a Sparse Code for Natural Images},
  journal = {Nature},
  volume = {381},
  number = {6583},
  pages = {607--609},
  year = {1996},
  doi = {10.1038/381607a0},
  url = {https://doi.org/10.1038/381607a0}
}

@article{aharon2006,
  author = {Aharon, Michal and Elad, Michael and Bruckstein, Alfred},
  title = {{K-SVD}: An Algorithm for Designing Overcomplete
           Dictionaries for Sparse Representation},
  journal = {IEEE Transactions on Signal Processing},
  volume = {54},
  number = {11},
  pages = {4311--4322},
  year = {2006},
  doi = {10.1109/TSP.2006.881199},
  url = {https://doi.org/10.1109/TSP.2006.881199}
}

@article{mairal2010,
  author = {Mairal, Julien and Bach, Francis and Ponce, Jean
            and Sapiro, Guillermo},
  title = {Online Learning for Matrix Factorization and Sparse Coding},
  journal = {Journal of Machine Learning Research},
  volume = {11},
  number = {2},
  pages = {19--60},
  year = {2010},
  url = {https://www.jmlr.org/papers/v11/mairal10a.html}
}

@article{templeton2024scaling,
  title   = {Scaling Monosemanticity: Extracting Interpretable
             Features from {Claude 3 Sonnet}},
  author  = {Templeton, Adly and
             Conerly, Tom and
             Marcus, Jonathan and
             Lindsey, Jack and
             Bricken, Trenton and
             Chen, Brian and
             Pearce, Adam and
             Citro, Craig and
             Ameisen, Emmanuel and
             Jones, Andy and
             Cunningham, Hoagy and
             Turner, Nicholas L. and
             McDougall, Callum and
             MacDiarmid, Monte and
             Freeman, C. Daniel and
             Sumers, Theodore R. and
             Rees, Edward and
             Batson, Joshua and
             Jermyn, Adam and
             Carter, Shan and
             Olah, Chris and
             Henighan, Tom},
  journal = {Transformer Circuits Thread},
  year    = {2024},
  url     = {https://transformer-circuits.pub/2024/scaling-monosemanticity/index.html}
}

@article{li2025geometry,
  title   = {The Geometry of Concepts:
             Sparse Autoencoder Feature Structure},
  author  = {Li, Yuxiao and
             Michaud, Eric J. and
             Baek, David D. and
             Engels, Joshua and
             Sun, Xiaoqing and
             Tegmark, Max},
  journal = {Entropy},
  volume  = {27},
  number  = {4},
  pages   = {344},
  year    = {2025},
  doi     = {10.3390/e27040344},
  url     = {https://doi.org/10.3390/e27040344}
}

@article{elhage2022superposition,
  title   = {Toy Models of Superposition},
  author  = {Elhage, Nelson and
             Hume, Tristan and
             Olsson, Catherine and
             Schiefer, Nicholas and
             Henighan, Tom and
             Kravec, Shauna and
             Hatfield-Dodds, Zac and
             Lasenby, Robert and
             Drain, Dawn and
             Chen, Carol and
             Grosse, Roger and
             McCandlish, Sam and
             Kaplan, Jared and
             Amodei, Dario and
             Wattenberg, Martin and
             Olah, Christopher},
  journal = {Transformer Circuits Thread},
  year    = {2022},
  eprint  = {2209.10652},
  archivePrefix = {arXiv},
  url     = {https://transformer-circuits.pub/2022/toy_model/index.html}
}

@incollection{johnson1984extensions,
  title     = {Extensions of {Lipschitz} Mappings
               into a {Hilbert} Space},
  author    = {Johnson, William B. and
               Lindenstrauss, Joram},
  booktitle = {Conference in Modern Analysis and Probability},
  series    = {Contemporary Mathematics},
  volume    = {26},
  pages     = {189--206},
  publisher = {American Mathematical Society},
  address   = {Providence, RI},
  year      = {1984},
  doi       = {10.1090/conm/026/737400},
  url       = {https://doi.org/10.1090/conm/026/737400}
}

@article{hanni2024mathematical,
  title   = {Mathematical Models of Computation in Superposition},
  author  = {H{\"a}nni, Kaarel and
             Mendel, Jake and
             Vaintrob, Dmitry and
             Chan, Lawrence},
  journal = {arXiv preprint arXiv:2408.05451},
  year    = {2024},
  eprint  = {2408.05451},
  archivePrefix = {arXiv},
  url     = {https://arxiv.org/abs/2408.05451}
}

@inproceedings{boggust2026semantic,
  author = {Boggust, Angie and
            Ren, Donghao and
            Assogba, Yannick and
            Moritz, Dominik and
            Satyanarayan, Arvind and
            Hohman, Fred},
  title = {Semantic Regexes: Auto-Interpreting {LLM}
           Features with a Structured Language},
  booktitle = {International Conference on Learning Representations},
  year = {2026},
  url = {https://openreview.net/forum?id=6GFznCBscH}
}

@article{wu2025interpreting,
  author = {Wu, Xuansheng and
            Yuan, Jiayi and
            Yao, Wenlin and
            Zhai, Xiaoming and
            Liu, Ninghao},
  title = {Interpreting and Steering {LLMs} with
           Mutual Information-based Explanations on
           Sparse Autoencoders},
  journal = {arXiv preprint arXiv:2502.15576},
  year = {2025},
  url = {https://arxiv.org/abs/2502.15576}
}

\clearpage


\appendix
\counterwithin{figure}{section}
\counterwithin{table}{section}

\section{Experimental Setup}
\label{app:qap-setup}

\paragraph{MLP inputs and outputs.}
At each token position we recorded the input $z$ to the MLP and its output $u$ before addition to the residual stream. We used the same positions across Blocks 0, 3, 9, 15, 21 and 27 of Qwen2.5-1.5B. Each of the 500 Brown documents contributed one 512-token passage, from which we sampled 96 positions uniformly without replacement. We assigned 300, 100, and 100 documents to train, validation, and test sets. We used the validation set to select routers, select neighbors for the non-overlap experiment, and identify examples of each feature's activity.

\paragraph{SAE Training.}
We trained separate SAEs on the input and output of each MLP. Each SAE's encoder retained (up to) the 16 largest positive scores. Over the training set, we minimized mean squared reconstruction error in standardized coordinates $$x \in \R^d, \qquad \Tilde{x} = \frac{x - \Bar{x}}{s}, \qquad s = \sqrt{\frac{1}{nd} \sum_{t=1}^n \| x_t - \Bar{x}\|^2_2}$$
and normalized decoder directions to unit length after each update. We computed $\bar{x}$ and $s$ separately for each SAE using its training data and held them fixed thereafter. Across blocks, test NMSE ranged from $0.304$ to $0.583$ for the read SAEs and from $0.320$ to $0.713$ for the write SAEs.

\begin{table}[htbp]
  \centering
  \caption{Training specifications for Qwen2.5-1.5B.}
  \label{tab:qap-training}
  \begingroup\small
\setlength{\tabcolsep}{3pt}\renewcommand{\arraystretch}{1.18}%
\begin{tabular*}{\linewidth}{@{\extracolsep{\fill}}llll@{}}
\toprule
Parameter & Read SAE & Write SAE & $\ell_1$ router \\
\midrule
Training positions & 28,800 & 28,800 & 28,800 \\
Dimensions & \(1{,}536\times 2{,}048\) & \(1{,}536\times 2{,}048\) & \(2{,}048\times 2{,}048\) \\
Sparsity or penalty & Top-16 & Top-16 & $\lambda \sum_{ij}|A_{ij}|$ \\
Target & MLP input $z$ & MLP output $u$ & MLP output $u$ \\
Loss & Standardized MSE & Standardized MSE & $\frac{1}{2n}\sum_t\|u_t-\hat u_t\|_2^2$ \\
Optimizer or solver & Adam & Adam & FISTA \\
Learning rate & \(7\times 10^{-4}\) & \(7\times 10^{-4}\) & Initialized at 1.0 \\
Batch size & 256 & 256 & Full (28,800) \\
Stopping rule & 18 epochs & 18 epochs & Gap $\le 10^{-4}$, KKT $\le 10^{-2}$ \\
Penalty grid & --- & --- & $\lambda_{\max}10^{-k/2},\ k=0,\ldots,6$ \\
Validation selection & --- & --- & Minimum MSE per cap \\
Avg. out-degree caps & --- & --- & 1, 4, 16 \\
\bottomrule
\end{tabular*}\endgroup%

\end{table}

\paragraph{QAP Training.}
After training the SAEs, we froze both dictionaries and trained the sparse router separately. Given MLP input $z$ and read activations $r(z)$, the QAP reconstruction is:
\begin{equation}
  \widehat u(z)=b+ \left[ QA \right] r(z)
  =b+\sum_j r_j(z)\sum_i A_{ij}q_i ,
  \label{eq:app-qap}
\end{equation}
We fit $A$ and the unpenalized intercept $b$ by minimizing Equation \ref{eq:objective_QAP} against the MLP's outputs. \textbf{Since the training objective is reconstruction of the MLP output $u$ rather than the write SAE's activations $w(u)$, we interpret $Ar(z)$ as a vector of coefficients weighting the write directions in $Q$.} In particular, $Ar(z)$ can contain negative entries even though $w(u)$ is nonnegative. We fit a sequence of routers by sweeping over the sparse regularization parameter $\lambda$, starting at the penalty $\lambda_{\max}$ at which a zero router is optimal and iteratively decreasing by a factor of $\sqrt{10}$. For each new $\lambda$, we initialized the solver with the preceding fit (Table~\ref{tab:qap-training}). We defined average out-degree as the number of nonzero entries of $A$ divided by the total number of reads. For each cap, we selected the router with the lowest validation MSE among those satisfying the cap. \textbf{As in the main paper, unless otherwise specified we report results at cap 4.}

\paragraph{Feature interpretation.}
We adapted existing automated feature interpretation procedures \citep{cunningham,boggust2026semantic,wu2025interpreting}. We extracted 177 contiguous text snippets of 64 tokens each from the Brown validation documents. For each SAE feature, we ranked the snippets by the maximum activation of the feature across their token positions. We supplied the five highest-activating
fragments, together with their per-token activation strengths rescaled to $[0,10]$, to Qwen2.5-1.5B-Instruct and requested a short description of the feature. We restricted this procedure to features whose activation varied within at least 20 fragments.

\paragraph{Feature eligibility.} For analyses conditioned on a feature (e.g. coactivation, non-overlap), we required the feature to activate on at least 48 (0.5\%) of test positions. We chose this common cutoff by checking the number of features and the fraction of activation events retained in each dictionary. An initial minimum cutoff of 96 (1\%) activations retained eligible features that accounted for less than $50\%$ of activation events in 11 of the 12 dictionaries. Relaxing the threshold to 48 (0.5\%) activations, each dictionary retained between 449 and 1,678 features, accounting for $81.8\%$ to $91.1\%$ of its activation events.

\paragraph{Intervention procedure.}
Since the SAEs were trained in standardized coordinates, we rescaled the read decoder vectors when intervening on the original MLP. Let $\tilde{p}_j$ denote the unit decoder vector of read $j$ and $s_z$ the standardization factor for the MLP input. We defined $p_j = s_z \tilde{p}_j$. To intervene on read $j$ by an amount $\delta$, we modified the MLP input as
\[
    z' = z + \delta p_j,
\]
where $\delta = -r_j(z)$ for read deletion. This procedure preserves the original SAE reconstruction residual. For the corresponding QAP intervention, we modified $r_j(z)$ by $\delta$ while holding all other read activations fixed, without re-encoding $z'$. Since the router was fit directly to the original MLP outputs, no additional rescaling of the write directions was necessary.

\paragraph{Averaging and standard deviations.}
We first averaged coactivation and non-overlap statistics over eligible features within each block and then averaged over the six blocks with equal weight. For a block with $n_b$ eligible features, let $x_{bi}$ denote the statistic for feature $i$ in block $b$. Across $B$ blocks, we computed the mean and standard deviation as
\[
  \bar{x} = \frac{1}{B}\sum_{b=1}^{B}\frac{1}{n_b}
  \sum_{i=1}^{n_b} x_{bi}, \qquad
  \mathrm{SD} = \left(
  \frac{1}{B}\sum_{b=1}^{B}\frac{1}{n_b}
  \sum_{i=1}^{n_b}(x_{bi}-\bar{x})^2
  \right)^{1/2}.
\]
This weighting accounts for both within-block and between-block variation while giving each block equal weight. For the intervention experiment (Section~\ref{ss:GlobalIntervention}), we computed the mean and standard deviation across all eligible edges, giving each edge equal weight. The reported standard deviations characterize the variation across eligible features or edges.

\paragraph{Matched controls for interventions.}
In our circuit case studies, we modified a read's contribution to the MLP input and measured the change in MLP output
projected along selected write directions. For each intervened read, we selected up to 32 matched controls with validation firing counts within $25\%$ of the read's own, prioritizing the closest firing counts. We required each control's decoder vector to have absolute cosine similarity below $0.25$ with every circuit read's decoder vector and excluded controls connected to any circuit write. We perturbed the MLP input along each control direction by the same magnitude as the original intervention. In the appendices, we also report matched write controls, selected by the same criteria with the roles of reads and writes reversed. For these controls, we projected the output change from the original intervention along the matched write directions.

\paragraph{Circuit discovery.}
We used the coactivation, non-overlap, and edge deletion results of Section~\ref{s:Experiments} to identify candidate circuits for further study. For example, two reads with positive connections to a common write suggested testing whether removing either read would decrease the MLP output's projection along the shared write direction. We inspected activating snippets and coactivation patterns on the Brown corpus to identify possible semantic relationships among connected features. We then conducted preliminary experiments on development prompts and passages to select circuits and formulate intervention predictions. Since circuit discovery included exploratory analyses of the Brown test set, we evaluated these predictions on separate prompts and passages.

\section{Additional Routing Measurements}
\label{app:qap-routing}

\subsection{Connectivity and Edge Deletion}

While we reported the average out-degree, it only provides a coarse description of feature connectivity. For example, the routers in Blocks~0 and~27 had similar average degrees ($1.47$ and $1.39$), yet $43.2\%$ of the reads in Block~0 had an outgoing edge compared to just $18.7\%$ in Block~27. Across the six blocks, 6,370 reads and 9,424 writes had at least one incident edge  (Table~\ref{tab:qap-graph}). 

In Section~\ref{ss:Accuracy_vs_Sparsity}, we reported the fraction of edges whose deletion increased projected MSE. Table~\ref{tab:qap-graph} additionally reports the corresponding median change in projected MSE. The magnitude of these changes should be interpreted with the large range of MLP output variances across blocks in mind. Pooling all 22,108 eligible edges across the six blocks, we found that $98.1\%$ were helpful for reconstruction. Stratifying by sign, $98.5\%$ of the 19,205 positive edges and $95.3\%$ of the 2,903 negative edges were helpful.

\begin{table}[htbp]
  \centering
  \caption{Detailed connectivity and edge deletion statistics at cap~4. ``Positive edges'' is the percentage of edges that had positive weights. ``Connected'' is the percentage of reads and writes that had at least one edge respectively. }
  \label{tab:qap-graph}
  \begingroup%
\small%
\setlength{\tabcolsep}{3pt}%
\renewcommand{\arraystretch}{1.15}%
\newcommand{\qapTopLine}[1]{\raisebox{-.75em}[0pt][0pt]{#1}}%
\begin{tabular*}{\linewidth}{@{\extracolsep{\fill}}ccccccc@{}}
\toprule
 & \qapTopLine{Average} & \qapTopLine{Positive} & \multicolumn{2}{c}{Connected (\%)} & \qapTopLine{Eligible} & \qapTopLine{Median} \\
\cmidrule(lr){4-5}
Block & out-degree & edges (\%) & Reads & Writes & signed edges & projected $\Delta\mathrm{MSE}$ \\
\midrule
0 & 1.47 & 96.9 & 43.2 & 80.8 & 2,765 & $+0.325$ \\
3 & 2.14 & 87.2 & 50.0 & 80.6 & 3,823 & $+0.049$ \\
9 & 3.14 & 90.8 & 84.6 & 96.1 & 5,602 & $+0.151$ \\
15 & 2.88 & 83.2 & 68.8 & 84.0 & 5,248 & $+0.072$ \\
21 & 1.18 & 98.8 & 45.7 & 69.7 & 2,141 & $+1.647$ \\
27 & 1.39 & 66.4 & 18.7 & 48.9 & 2,529 & $+7.512$ \\
\bottomrule
\end{tabular*}%
\endgroup%

\end{table}

\subsection{Detailed Intervention Statistics}
\label{app:qap-interventions}

Table~\ref{tab:intervention_blocks} gives the block-wise results, expanding on the statistics reported in Table~\ref{tab:intervention_by_sign} of Section~\ref{ss:GlobalIntervention}. Across the 5,091 eligible reads, we performed 526,244 read deletions. Since we measured the change in the MLP output along the write direction of each eligible outgoing edge, these deletions gave 5,113,450 projected changes across 22,108 edges.

\begin{table}[tbp]
  \centering
  \setlength{\tabcolsep}{3pt}

  \begin{minipage}[t]{0.55\linewidth}
    \centering
    \vspace{0pt}
    \caption{Block-wise intervention statistics, as mean (SD) over eligible edges.}
    \label{tab:intervention_blocks}
    \resizebox{\linewidth}{!}{%
      \begingroup%
\small%
\setlength{\tabcolsep}{1.5pt}%
\renewcommand{\arraystretch}{1.18}%
\begin{tabular*}{\linewidth}{@{\extracolsep{\fill}}cccc@{}}
\toprule
Block & Sign agreement (\%) & Edge RAE & Full column RAE \\
\midrule
0 & $86.98\,(16.88)$ & $0.800\,(0.211)$ & $0.654\,(0.424)$ \\
3 & $82.46\,(19.37)$ & $0.875\,(0.399)$ & $0.801\,(0.476)$ \\
9 & $95.63\,(10.66)$ & $0.687\,(0.274)$ & $0.581\,(0.392)$ \\
15 & $95.91\,(12.00)$ & $0.759\,(0.248)$ & $0.578\,(0.386)$ \\
21 & $95.86\,(11.10)$ & $0.674\,(0.252)$ & $0.633\,(0.746)$ \\
27 & $94.82\,(19.15)$ & $0.852\,(0.303)$ & $0.566\,(0.534)$ \\
\bottomrule
\end{tabular*}%
\endgroup%
    }
  \end{minipage}\hfill%
  \begin{minipage}[t]{0.4\linewidth}
    \centering
    \vspace{0pt}
    \caption{Relative absolute error of four intervention predictors, as mean (SD) over all eligible edges.}
    \label{tab:intervention_progression}
    \resizebox{\linewidth}{!}{%
      \begingroup%
\small%
\setlength{\tabcolsep}{1.5pt}%
\renewcommand{\arraystretch}{1.18}%
\begin{tabular*}{\linewidth}{@{\extracolsep{\fill}}lc@{}}
\toprule
Predictor & RAE \\
\midrule
Zero change & $1.000\,(0.000)$ \\
Permuted edge & $0.994\,(0.608)$ \\
Learned edge & $0.768\,(0.298)$ \\
Full column & $0.631\,(0.479)$ \\
\bottomrule
\end{tabular*}%
\endgroup%
    }
  \end{minipage}

  \par\vspace{1em}

  \begin{minipage}[t]{\linewidth}
    \centering
    \caption{Intervention statistics restricted to inactive write examples, as mean (SD) over eligible edges.}
    \label{tab:intervention_inactive}
    \begingroup%
\small%
\setlength{\tabcolsep}{1.5pt}%
\renewcommand{\arraystretch}{1.18}%
\begin{tabular*}{\linewidth}{@{\extracolsep{\fill}}cccccc@{}}
\toprule
& & & \multicolumn{3}{c}{Full column} \\
\cmidrule{4-6}
Block & \smash{\shortstack{Inactive write\\examples (\%)}} & Edge RAE & Sign agreement (\%) & RAE & \% edges with RAE $< 1$ \\
\midrule
0 & 82.08 & $1.142\,(1.142)$ & $83.83\,(17.23)$ & $1.186\,(1.671)$ & 65.42 \\
3 & 92.85 & $1.197\,(1.442)$ & $79.84\,(21.46)$ & $1.186\,(1.767)$ & 68.30 \\
\addlinespace[4pt]
9 & 84.21 & $0.687\,(0.290)$ & $94.85\,(12.61)$ & $0.596\,(0.416)$ & 92.32 \\
15 & 88.14 & $0.762\,(0.270)$ & $95.63\,(12.38)$ & $0.590\,(0.414)$ & 92.13 \\
21 & 79.74 & $0.708\,(0.456)$ & $94.69\,(13.60)$ & $0.713\,(0.870)$ & 88.60 \\
27 & 93.27 & $0.852\,(0.280)$ & $97.44\,(11.06)$ & $0.576\,(0.555)$ & 87.43 \\
\bottomrule
\end{tabular*}%
\endgroup%

  \end{minipage}
\end{table}

For Figure~\ref{fig:intervention_block_RAE}, we computed paired differences by subtracting each edge's permutation-averaged RAE from its learned RAE, and we reported the median and interquartile range of these differences within each block. As a follow-up, Table~\ref{tab:intervention_progression} compares four predictors over all eligible edges: predicting zero change, the edge-only predictions of the permuted and learned routers, and the learned router's full column prediction. For the 1,000 permuted routers, we first averaged each edge's RAE over permutations before computing the mean and SD over edges. Interestingly, while permuting edge magnitudes preserves sign agreement exactly, the resulting mean RAE of 0.994 is nearly that of predicting zero change.

Table~\ref{tab:intervention_inactive} reports block-wise statistics restricted to edge-position pairs where the write's SAE activation was zero both before and after the intervention. As reported in Section~\ref{ss:GlobalIntervention}, $89.0\%$ of all edge-position pairs fell in this category. Stratifying by block, we found that this percentage ranged from $79.7\%$ to $93.3\%$.

We observed a marked difference between the earlier blocks (0 and 3) and later blocks (9, 15, 21 and 27). In the earlier blocks, both the individual edge and full column predictions had mean RAEs above one, meaning that on average predicting zero change gave lower error. In the later blocks, both predictors had mean RAEs comfortably below one. This distinction is also apparent in the sign agreement and the percentage of edges whose full column prediction had RAE below one. The large standard deviations in Blocks~0 and~3 reflect, in part, a number of edges with particularly large errors. For example, all 29 edges with individual edge RAE above 10 and all 42 edges with full column RAE above 10 occurred in these two blocks. Despite the mean RAEs exceeding one, the median individual edge RAEs in Blocks~0 and~3 were 0.916 and 0.939 respectively, and the corresponding median full column RAEs were 0.760 and 0.825. In contrast, across the 15,520 eligible edges in the later blocks, restricting to inactive writes increased the mean individual edge RAE only slightly, from 0.736 to 0.742, and the mean full column RAE from 0.585 to 0.607. Thus, in these blocks, individual edges retained much of their predictive power even when the corresponding write's SAE activation remained zero. These results illustrate that changes in the MLP output along feature directions can be predictable, even when the corresponding feature activations remain zero.

\subsection{Detailed Coactivation Statistics}
\begin{figure}[htbp]
  \centering
  \includegraphics[width=\linewidth,height=.9\textheight,keepaspectratio]{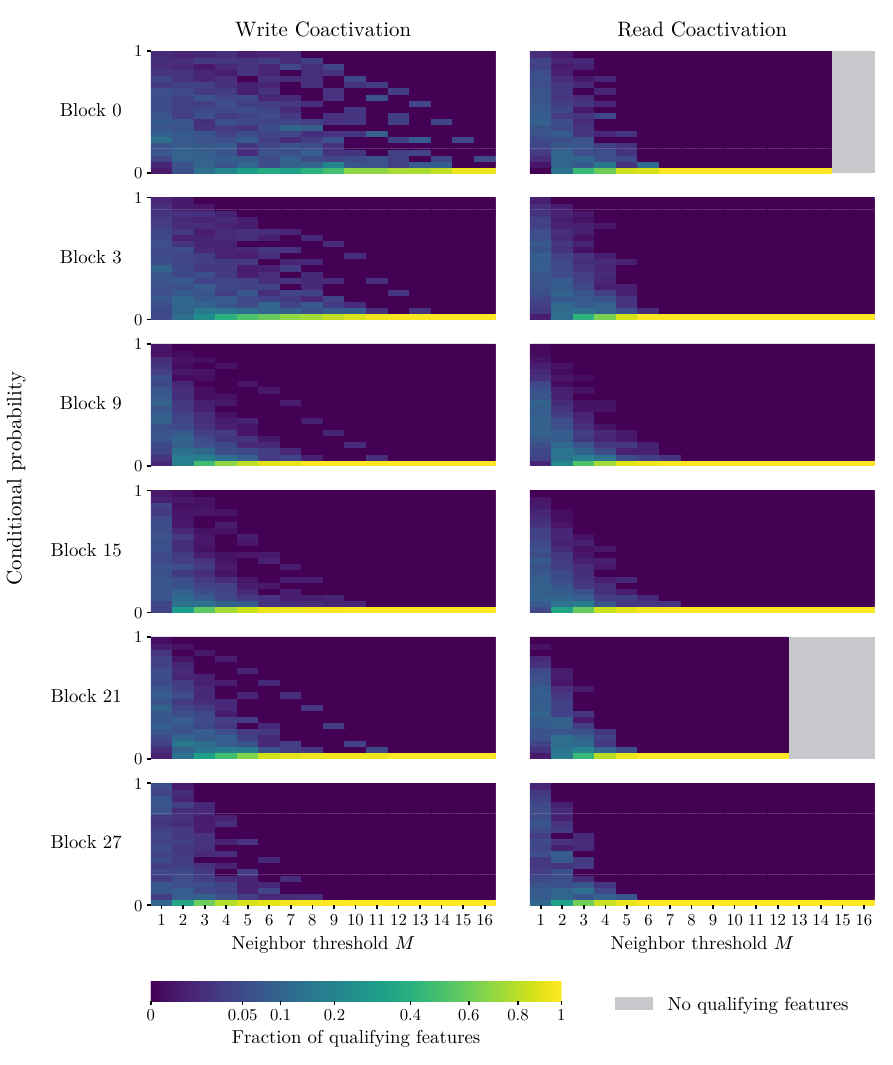}
  \caption{Coactivation distributions at cap~4. Each column at threshold
  $M$ is a histogram over focal features with at least $M$ positive
  neighbors. Gray columns had no eligible features.}
  \label{fig:qap-coactivation}
\end{figure}

In Table~\ref{tab:FanOutAggregate}, we listed aggregate coactivation statistics for various neighbor thresholds $M$, requiring that an eligible feature be connected to at least $M$ neighbors. For $M=1,2,4$, the number of eligible reads decreased from 5,032 to 3,309 to 1,544, and the number of eligible writes from 6,702 to 4,311 to 1,218. Figure~\ref{fig:qap-coactivation} shows the distributions of the conditional coactivation frequencies $F_j(M)$ and $G_i(M)$ from Section~\ref{ss:Coactivation}. Of the 8,558 eligible reads and 7,921 eligible writes, 3,309 reads and 4,311 writes had at least two positive neighbors. Among these multiply-connected features, the mean values of $F_j(2)$ and $G_i(2)$ were $26.0\%$ and $21.9\%$ respectively. For comparison, we measured the same coactivation events over \textbf{all} test positions, including those where the feature was inactive. The resulting unconditional coactivation rates, averaged within each block, ranged from $0.64\%$ to $3.43\%$ for writes and from $0.48\%$ to $1.48\%$ for reads.

Raising the degree cap from 1 to 16 increased the number of reads with at least two positive neighbors from 535 to 6,597. Among such reads, write coactivation rates at $M=2$ were $35.8\%$, $26.0\%$ and $28.1\%$ at caps 1, 4 and 16 respectively. The corresponding read coactivation rates were $30.1\%$, $21.9\%$ and $28.9\%$. At cap~4, varying the minimum activation count over $\{24, 48, 96\}$ gave write coactivation rates of $\{ 25.1\%, 26.0\%, 29.9\% \}$ and read coactivation
rates of $\{ 21.3\%, 21.9\%, 24.5\%\}$ respectively.

\clearpage

\subsection{Non-overlap and Read Strength}\label{apx:non-overlap_readstrength}
\begin{figure}[htbp]
  \centering
  \includegraphics[width=\linewidth,height=.80\textheight,keepaspectratio]{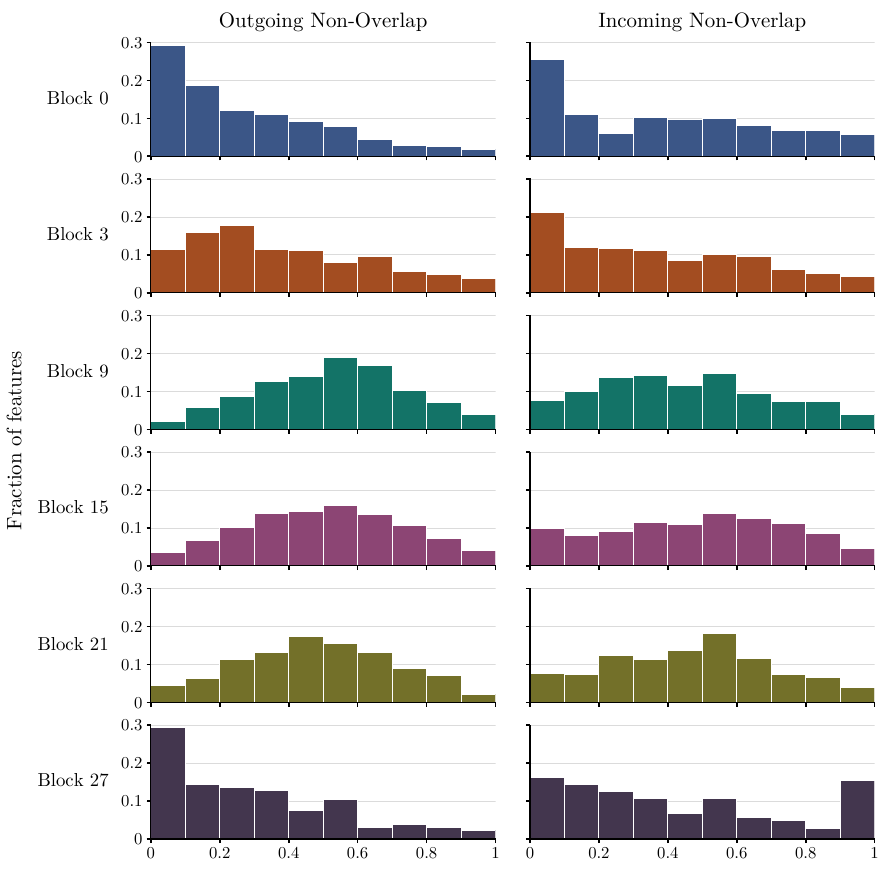}
  \caption{Distribution of non-overlap statistics in the six Qwen2.5-1.5B blocks. Higher values indicate less overlap
  between a feature's two most coactive neighbors when the feature is active.}
  \label{fig:qap-non-overlap}
\end{figure}

We also  provide the histograms for the non-overlap statistics of Section~\ref{ss:non-overlap} in Figure~\ref{fig:qap-non-overlap}, showing that their distributions differ across blocks. For example, in Blocks~0 and~27 the most common outgoing non-overlap values fell in the lowest bin. In Blocks~9, 15 and~21, much of the distribution lay near the middle of the range. Originally, we computed the non-overlap statistics over positions where the common feature was only required to be active. Following up for outgoing non-overlap, we further restricted to test positions where the common read was highly active and recomputed the non-overlap statistic. Highly active was defined as an activation strength at or above the 75th percentile among a read's positive activations on the validation set. Of the 2,549 reads eligible in the original outgoing non-overlap experiment, 326 had $\geq 48$ high activations on test positions and $\geq 10$ coactivations with each selected write on those positions.

\begin{figure}[htbp]
  \centering
  \includegraphics[width=.9\linewidth]{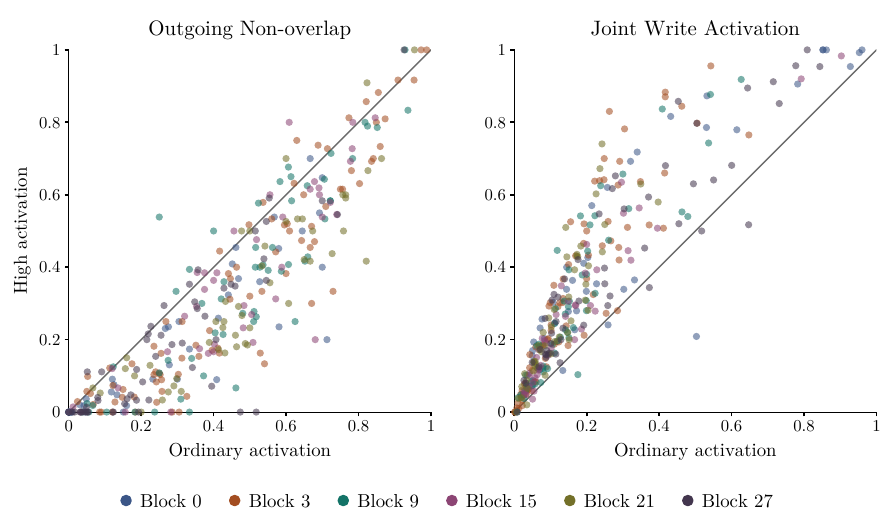}
  \caption{Effect of activation strength on non-overlap and joint write activation. For each of the 326 eligible reads, its $(x,y)$ point contains the corresponding statistics computed over the original test positions $x$ and the subset of highly active positions $y$.}
  \label{fig:qap-strength}
\end{figure}

For each of these 326 reads, we compared its selected pair of writes over the original active positions and the subset of highly active positions. In addition to $H_j$, we computed the fraction of positions in each set on which both writes fired. Median outgoing non-overlap fell from $0.423$ to $0.255$ and the median joint activation rate rose from $14.2\%$ to $27.5\%$ (Figure~\ref{fig:qap-strength}). Both trends held individually in all six blocks. Joint activation increased for 308 of the 326 pairs, while non-overlap decreased for 269. Note that an increase in joint
activation does not imply a decrease in non-overlap, since the latter also depends on the activation rate of the less frequent write. Indeed, both statistics increased for just 35 reads. These results suggest that non-overlap also varies with the strength of the common read. One explanation is that strong read activations push multiple neighboring
writes to coactivate, while weaker read activations leave room for other contextual features to determine which writes fire.

\clearpage

\section{Comparison to Transcoders and Alternative Estimators}
\label{app:qap-comparison}

In this section, we compare the $\ell_1$ router of the main body to two other methods: a correlation-based router and transcoders.

\paragraph{Correlation-based router.}
We considered a second way of selecting edges between the same two dictionaries. For each read and write, we computed the Pearson correlation between their SAE activations on the training set and ranked all $2048^2$ possible edges by absolute correlation. For each candidate average out-degree $d \in \{0.25,0.5,1,2,4,8,16\}$, we retained the $2048d$ highest-ranked edges. Denoting the corresponding index set by $I$, we jointly fit the router and intercept via unpenalized least squares:
\begin{equation}\label{eq:correlation_QAP_objective}
    \min_{A_I,b} \frac{1}{2n} \sum_t
    \|u_t - QA_I r(z_t) - b\|_2^2,
\end{equation}
where $A_I$ is constrained to have nonzero entries only over $I$. For each average out-degree cap, we selected the router with the lowest validation MSE satisfying the cap in $\{ 1,4,16\}$.

\paragraph{Transcoder.}
We trained one transcoder per block on the same training set of MLP input-output pairs. We matched the read SAE's width of 2,048, the Top-16 activation budget, and the 18 training epochs. By collapsing the write dictionary $d_j = \sum_{i}q_i A_{ij}$, one can functionally reduce QAP to a transcoder: $$QA r(z) = \sum_{i,j} q_i A_{ij} r_j(z) = \sum_{j} d_j r_j(z)$$ However, as noted in Section~\ref{sec:related}, collapsing $Q$ and $A$ into a single decoder obscures the routing relationships between independently learned features. Retaining this factorization allows us to directly study coactivation, non-overlap, semantic composition, context-dependent reinforcement, and other feature-routing behaviors.

\begin{figure}[htbp]
  \centering
  \includegraphics[width=\linewidth]{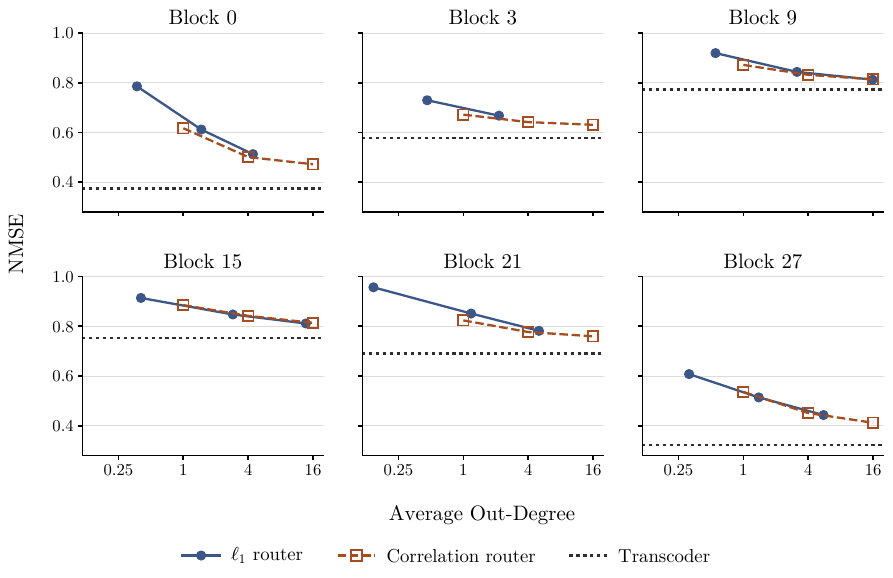}
  \caption{Test NMSE vs. log average out-degree. Points correspond to the routers selected at caps 1, 4 and 16. For Block~3, the same $\ell_1$ fit was selected at caps 4 and 16. Each dotted line gives the error of the block's transcoder, which has no routing degree.}
  \label{fig:qap-estimators}
\end{figure}

\subsection{Reconstruction Error and Helpful Edges}

The transcoder had the lowest test error in all 18 block--cap
comparisons (Figure~\ref{fig:qap-estimators}). At cap~4, mean
NMSE was $0.5817$ for the transcoder, $0.6740$ for the correlation
router, and $0.7225$ for the $\ell_1$ router. On average, all
three methods explained less than half of the MLP output's
variance. However, as discussed in Section~\ref{s:Generalization}
and Appendix~\ref{app:qap-generalization}, reconstruction accuracy
alone can be a poor indicator of a method's utility for
interpretability and intervention prediction.

We favored the $\ell_1$ router for studying individual routing
relationships. While the correlation router selects edges
according to pairwise correlations between read and write
activations, the $\ell_1$ router jointly selects edges and
estimates their weights, allowing edge selection to account for
the contributions of other features to the reconstruction.
Empirically, although the correlation router achieved lower
NMSE in 16 of the 18 comparisons, it also used the full degree
budget in every case. At cap~4, the average out-degrees were
$4.00$ and $2.03$ for the correlation and $\ell_1$ routers
respectively. Furthermore, the $\ell_1$ router had a higher
fraction of reconstructively helpful edges in all 18 comparisons.
At cap~4, averaging the percentages across blocks with equal
weight, $98.4\%$ of the $\ell_1$ router's eligible edges were
reconstructively helpful compared to $78.1\%$ for the correlation
router (Table~\ref{tab:qap-estimators}). Both routers exhibited
substantial coactivation in both directions.

Thus, the $\ell_1$ router produced a sparser graph in which a
greater proportion of individual edges contributed meaningfully
to reconstruction. Moreover, despite its higher reconstruction
error, $94.8\%$ of its eligible edges at cap~4 predicted
intervention effects more accurately than predicting zero change
(Section~\ref{ss:GlobalIntervention}). Whether alternative
estimators of $A$, including the correlation-based router,
yield more accurate intervention predictions remains an open
question.
\begin{table}[htbp]
  \centering
  \caption{Comparison of routers at cap~4, by mean (SD) over features and blocks.}
  \label{tab:qap-estimators}
  \begingroup%
\small%
\setlength{\tabcolsep}{3pt}%
\renewcommand{\arraystretch}{1.15}%
\begin{tabular}{@{}l@{\hspace{20pt}}c@{\hspace{20pt}}c@{}}
\toprule
Metric & $\ell_1$ router & Correlation router \\
\midrule
NMSE & 0.7225 & 0.6740 \\
Realized average out-degree & 2.03 & 4.00 \\
Helpful edges (\%) & 98.4 & 78.1 \\
Write coactivation at $M=2$ (\%) & \(26.0\,(22.9)\) & \(23.6\,(23.0)\) \\
Read coactivation at $M=2$ (\%) & \(21.9\,(19.5)\) & \(27.1\,(22.6)\) \\
\bottomrule
\end{tabular}%
\endgroup%

\end{table}

\section{Pronoun and sentence-start circuit}
\label{app:qap-pronoun}

\subsection{Constructing Targeted Passages}
As mentioned in Appendix \ref{app:qap-setup}, we assigned interpretations to the features by looking at the text snippets they most strongly activated on. Table~\ref{tab:qap-pronoun-examples} provides examples of highly activating snippets for each circuit feature. 

\begin{table}[htbp]
  \centering
  \caption{Two examples of strongly activating snippets for each circuit feature. Each snippet ends at the scored token.}
  \label{tab:qap-pronoun-examples}
  \begingroup%
\small%
\setlength{\tabcolsep}{1.2pt}%
\renewcommand{\arraystretch}{1.15}%
\begin{tabular*}{\linewidth}{@{\extracolsep{\fill}}llll@{}}
\toprule
Type & Feature & \multicolumn{2}{c}{Activating snippets} \\
\midrule
Read & Pronoun & \ldots\,Eisenhower retired . Now \underline{he} & \ldots\,for a change , and \underline{he} \\
Read & Sentence start & \ldots\,in defense considerations . \underline{The} & \ldots\,he ever gets caught at . \underline{The} \\
\addlinespace[3pt]
Write & Sentence-initial pronoun & \ldots\,he might say or do . \underline{He} & \ldots\,an open primary . \underline{He} \\
Write & Noninitial pronoun & \ldots\,received there , since \underline{he} & \ldots\,he said as gently as \underline{he} \\
Write & Sentence-initial “The” & \ldots\,an insane fear . \underline{The} & \ldots\,`` She isn't , mister '' . \underline{The} \\
\bottomrule
\end{tabular*}%
\endgroup%

\end{table}

To target specific read configurations, we constructed text snippets in the following manner. We first constructed six sentence templates with blanks for a name and an object, e.g. ``[name] made a sketch of the [object]''. We then filled each template with four name--object pairs, yielding 24 distinct snippet families. For each family, we generated 4 text snippets by appending one of ``because he'', ``. The'', ``. He'', or ``because a''. These endings were designed to selectively activate just \textit{pronoun}, \textit{sentence-start}, both reads, or neither read respectively. We measured activations and performed interventions at the final token of each of the resulting 96 prompts, looking at both the change in QAP prediction and MLP output:
\begin{gather*}
    z' = z - r_j(z) p_j\\
    \Delta_{QAP} = QA \left[ r(z) - e_j r_j(z) \right] - QA r(z) = - r_j(z) QA_{:j}\\
    \Delta_{MLP} = MLP(z') - MLP(z)
\end{gather*}
where $e_j$ is the $j^{th}$ coordinate vector. Both changes were projected along the corresponding write directions. Throughout our circuit case studies, we used the full column predictions as in Equation~\ref{eq:FullColumnDelta}. We restricted our analysis to prompts that elicited their intended read configurations: 2 of the 24 ``because he'' variants unexpectedly activated both reads and were dropped, leaving 94 prompts across 24 families. For additive interventions, we used the 75th percentile of each read's positive activations on the validation set, giving $\alpha_{\text{pronoun}}=15.266$ and $\alpha_{\text{sentence-start}}=9.258$. When testing crossed inhibition by adding a read, we required the corresponding specialized write to be active before intervention. For the reverse deletion experiments, we required only that both reads were initially active.

\begin{table}[htbp]
  \centering
  \caption{Pronoun-and-start circuit: interventions by initial read configuration. We looked at the intervention's effect on both the MLP output and QAP prediction, with the \emph{Sign Matches} column recording how often these changes agreed in sign. The two rank columns use the matched controls defined in Appendix~\ref{app:qap-setup} for both read and write directions, compared against the MLP change.}
  \label{tab:qap-pronoun-edits}
  \begingroup%
\footnotesize%
\setlength{\tabcolsep}{1.2pt}%
\renewcommand{\arraystretch}{1.15}%
\begin{tabular*}{\linewidth}{@{\extracolsep{\fill}}lllccccc@{}}
\toprule\addlinespace[3pt]
\multirow{2.6}{*}[1pt]{\shortstack[l]{Read\\configuration}} & \multirow{2.6}{*}[1pt]{\shortstack[l]{Read\\intervention}} & \multirow{2.6}{*}[1pt]{\shortstack[l]{Measured\\write}} & \multicolumn{2}{c}{Median $\Delta$} & \multirow{2.6}{*}{Sign Matches} & \multicolumn{2}{c}{Matched rank} \\
\cmidrule(lr){4-5}\cmidrule(l){7-8}
 &  &  & QAP Prediction & MLP &  & Read & Write \\
\addlinespace[4pt]\midrule
Pronoun only & Delete Pronoun & Initial pronoun & $-2.247$ & $-3.313$ & 22/22 & 0/32 & 0/32 \\
Starter only & Delete Starter & Initial pronoun & $-1.559$ & $-2.196$ & 24/24 & 0/19 & 0/32 \\
\midrule
Both & Delete Pronoun & Initial pronoun & $-2.135$ & $-3.918$ & 24/24 & 0/32 & 0/32 \\
Both & Delete Starter & Initial pronoun & $-1.315$ & $-2.861$ & 24/24 & 0/19 & 0/32 \\
\midrule
Pronoun only & Delete Pronoun & Noninitial pronoun & $-2.944$ & $-5.039$ & 22/22 & 0/32 & 0/32 \\
Starter only & Delete Starter & Initial ``The'' & $-1.226$ & $-1.480$ & 24/24 & 0/19 & 1/32 \\
\midrule
Starter only & Add Pronoun & Initial ``The'' & $-0.083$ & $-0.405$ & 24/24 & 7/32 & 19/32 \\
Pronoun only & Add Starter & Noninitial pronoun & $-0.135$ & $-0.282$ & 22/22 & 3/19 & 12/32 \\
\midrule
Both & Delete Pronoun & Initial ``The'' & $+0.095$ & $+0.410$ & 24/24 & --- & --- \\
Both & Delete Starter & Noninitial pronoun & $+0.146$ & $-0.023$ & 10/24 & --- & --- \\
\bottomrule
\end{tabular*}%
\endgroup%

\end{table}

\subsection{Expanded Intervention Experiments}
In Table~\ref{tab:qap-pronoun-edits}, we report the results of expanded intervention experiments. We additionally looked at an intervention's effect on the QAP prediction and recorded how often the QAP and MLP changes had the same sign. In addition to the usual matched control for the read intervention, we also measured the MLP output change projected along several write directions. For both matched controls, we ranked them in the order of the predicted direction and recorded how many controls had an effect greater than or equal to the observed MLP change. A rank of zero means the intervention's effect was greater than any matched control. The first six rows of Table~\ref{tab:qap-pronoun-edits} corroborate the findings of the main text.

\paragraph{Limitations of the crossed inhibition interpretation.} However, the last four rows suggest two limitations of the crossed inhibition characterization. While both addition experiments produced effects consistent with the circuit's negative edges, we found that these effects extended to other write directions as well. Adding one read (third/fourth rows from bottom) decreased the MLP output along the other specialized write's direction, but 19/32 and 12/32 matched write directions also produced changes at least as large under the same intervention. Furthermore, when both reads were active we found removing one read actually caused an observed decrease along the other specialized write's direction (bottom row), contradicting the expected effect under negative connections.

\section{Article and Preposition Circuit}
\label{app:qap-article}

\subsection{Selecting and Matching Passages}
Table~\ref{tab:qap-article-examples} shows activating text snippets for each of the circuit's features. We used four Gutenberg books during circuit discovery and to develop the passage matching criteria. After fixing the circuit and these criteria, we searched eight additional Gutenberg books for suitable passage pairs.
\begin{table}[htbp]
  \centering
  \caption{Two examples of strongly activating snippets for each circuit feature. Each snippet ends at the scored token.}
  \label{tab:qap-article-examples}
  \begingroup%
\small%
\setlength{\tabcolsep}{1.2pt}%
\renewcommand{\arraystretch}{1.15}%
\begin{tabular*}{\linewidth}{@{\extracolsep{\fill}}llll@{}}
\toprule
Type & Feature & \multicolumn{2}{c}{Activating snippets} \\
\midrule
Read & Indefinite article & \ldots\,action in relation to \underline{a} & \ldots\,the visible appearance of \underline{a} \\
Read & Article context & \ldots\,prevents the occurrence of \underline{an} & \ldots\,he did develop toward \underline{a} \\
Read & \textit{in $\langle$article$\rangle$} & \ldots\,the final crisis in \underline{a} & \ldots\,where it is wanted . In \underline{a} \\
\addlinespace[3pt]
Write & General article & \ldots\,The net result is \underline{a} & \ldots\,and as a basis for \underline{a} \\
Write & \textit{in a/an} & \ldots\,best meals we'd had in \underline{a} & \ldots\,it is wanted . In \underline{a} \\
\bottomrule
\end{tabular*}%
\endgroup%
\end{table}

We sampled disjoint 128-token snippets and searched for occurrences of the indefinite articles \emph{a} and \emph{an}, ignoring case and excluding the first 16 tokens of each snippet. We required the \textit{indefinite-article} read to be active and separated passages into two categories:
\begin{itemize}
    \item Category $A$: The article followed a preposition from the list below. \textit{article-context}
    was active and \textit{in-article} was inactive.
    \item Category $B$: The article followed ``in''. \textit{in-article} was active and \textit{article-context} was inactive.
\end{itemize}
The prepositions considered for context $A$ were:
``of'', ``to'', ``for'', ``as'', ``toward'', ``towards'', ``on'', ``at'', ``with'', ``from'', ``by'', ``without'', ``like'', ``upon'', ``into'', ``over'', ``under'', ``through'', ``about'', ``after'', and ``before''.

Among 141,680 token positions, we identified 142 eligible positions for category $A$ and 63 for category $B$. We matched passages without replacement by \textit{indefinite-article} activation strength, prioritizing identical article token IDs. Of 24 attempted matches, 23 satisfied our matching criteria. Across these pairs, the median absolute activation difference was $0.054$, and no pair differed by more than $5.1\%$ of the larger activation.

\subsection{Intervention Specificity and Prediction Errors}

Table~\ref{tab:qap-article-edits} provides further evidence for the specificity of context-dependent reinforcement. For both contextual reads (rows~3 and~8), deletion decreased the projection along the respective preferred write direction in all 23 passages, and none of the matched read or write controls yielded an effect as large. By comparison, the crossed addition interventions in Case Study~A produced equally consistent decreases, but changes of comparable magnitude were common along other write directions.

In the experiment of Figure~\ref{fig:CaseStudyB_prediction}, adding the two contextual reads to the \textit{indefinite-article} read reduced the prediction error in 19 of 23 pairs projected along \textit{general article} and all 23 pairs projected along \textit{in a/an}. Restricting to the 14 pairs with identical article tokens, the observed median $A-B$ differences remained positive for \textit{general article} and negative for \textit{in a/an}.

\begin{table}[htbp]
  \centering
  \caption{Article-and-preposition circuit: interventions across 23 matched Gutenberg passage pairs. Matched controls compare against the MLP output.}
  \label{tab:qap-article-edits}
  \begingroup%
\footnotesize%
\setlength{\tabcolsep}{1.2pt}%
\renewcommand{\arraystretch}{1.15}%
\begin{tabular*}{\linewidth}{@{\extracolsep{\fill}}lllccccc@{}}
\toprule\addlinespace[3pt]
\multirow{2.6}{*}{Category} & \multirow{2.6}{*}[1pt]{\shortstack[l]{Read\\intervention}} & \multirow{2.6}{*}[1pt]{\shortstack[l]{Measured\\write}} & \multicolumn{2}{c}{Median $\Delta$} & \multirow{2.6}{*}{Sign Matches} & \multicolumn{2}{c}{Matched rank} \\
\cmidrule(lr){4-5}\cmidrule(l){7-8}
 &  &  & QAP Prediction & MLP &  & Read & Write \\
\addlinespace[4pt]\midrule
A & Delete Indefinite article & General article & $-0.447$ & $-0.683$ & 23/23 & 0/32 & 0/32 \\
A & Delete Indefinite article & \textit{in a/an} & $-0.283$ & $-0.373$ & 23/23 & 0/32 & 0/32 \\
\midrule
A & Delete Article context & General article & $-1.233$ & $-0.887$ & 23/23 & 0/32 & 0/32 \\
A & Delete Article context & \textit{in a/an} & $-0.249$ & $-0.304$ & 23/23 & 0/32 & 0/32 \\
\midrule
B & Delete Indefinite article & General article & $-0.440$ & $-0.487$ & 23/23 & 0/32 & 0/32 \\
B & Delete Indefinite article & \textit{in a/an} & $-0.279$ & $-0.540$ & 23/23 & 0/32 & 0/32 \\
\midrule
B & Delete \textit{in $\langle$article$\rangle$} & General article & $-0.328$ & $-0.228$ & 23/23 & 5/32 & 16/32 \\
B & Delete \textit{in $\langle$article$\rangle$} & \textit{in a/an} & $-1.654$ & $-1.820$ & 23/23 & 0/32 & 0/32 \\
\bottomrule
\end{tabular*}%
\endgroup%

\end{table}

\clearpage

\section{Predicting MLP Output vs SAE Activations}
\label{app:qap-inactive}

We emphasize that QAP is trained to reconstruct the MLP output $u$, whereas the output SAE activations $w(u)$ are subject to a Top-16 budget. Consequently, an intervention can nudge the MLP output along a write direction while leaving the corresponding SAE activation unchanged. We revisited the interventions of both case studies to examine this distinction.

Of the 188 interventions in Case Study~A and 92 interventions in Case Study~B, 87 and 76 respectively preserved the activation statuses (on or off) of all writes in their respective circuits. More interestingly, we examined interventions for which an individual write remained inactive both before and after the
edit. QAP correctly predicted the sign of the observed change along the corresponding write direction in every example reported in Tables~\ref{tab:qap-pronoun-inactive} and~\ref{tab:qap-article-inactive}, although it occasionally overestimates the magnitude of the change. These results suggest that training to reconstruct the MLP output allows QAP to identify directional changes that might otherwise go undetected when examining individual SAE activations. Indeed, we characterize QAP as reconstructing the MLP output using only linear combinations of the output dictionary $Q$, where $Ar(z)$ represents these linear weights rather than approximations of SAE activations.

\begin{table}[htbp]
  \centering
  \caption{Case Study~A. Intervention results restricted to snippets where the measured write remained inactive before and after intervention.}
  \label{tab:qap-pronoun-inactive}
  \begingroup\footnotesize
\setlength{\tabcolsep}{2pt}\renewcommand{\arraystretch}{1.15}%
\begin{tabular*}{\linewidth}{@{\extracolsep{\fill}}lllcccc@{}}
\toprule
Read & Read & Measured & \multirow{2.6}{*}{Inactive throughout} & \multicolumn{2}{c}{Median $\Delta$} & \multirow{2.6}{*}{Sign matches} \\
\cmidrule(lr){5-6}
configuration & intervention & write & & QAP Prediction & MLP & \\
\midrule
Pronoun only & Add Starter & Initial ``The'' & 22 & $+0.95$ & $+0.41$ & 22/22 \\
\addlinespace[3pt]
Starter only & Delete Starter & Initial pronoun & 24 & $-1.56$ & $-2.20$ & 24/24 \\
Starter only & Delete Starter & Noninitial pronoun & 24 & $+0.17$ & $+0.32$ & 24/24 \\
Starter only & Add Pronoun & Noninitial pronoun & 24 & $+2.45$ & $+1.00$ & 24/24 \\
\addlinespace[3pt]
Both & Delete Pronoun & Initial ``The'' & 24 & $+0.09$ & $+0.41$ & 24/24 \\
Both & Delete Starter & Initial ``The'' & 24 & $-1.03$ & $-0.45$ & 24/24 \\
\addlinespace[3pt]
Neither & Add Pronoun & Initial pronoun & 24 & $+1.87$ & $+1.77$ & 24/24 \\
Neither & Add Starter & Initial pronoun & 24 & $+1.21$ & $+1.13$ & 24/24 \\
\bottomrule
\end{tabular*}\endgroup%

\end{table}

\begin{table}[htbp]
  \centering
  \caption{Case Study~B. Intervention results restricted to passages where the measured write remained inactive both before and after intervention.}
  \label{tab:qap-article-inactive}
  \begingroup\footnotesize
\setlength{\tabcolsep}{2pt}\renewcommand{\arraystretch}{1.15}%
\begin{tabular*}{\linewidth}{@{\extracolsep{\fill}}lllcccc@{}}
\toprule
 & Read & Measured & \multirow{2.6}{*}{Inactive throughout} & \multicolumn{2}{c}{Median $\Delta$} & \multirow{2.6}{*}{Sign matches} \\
\cmidrule(lr){5-6}
Context & intervention & write & & QAP Prediction & MLP & \\
\midrule
A & Delete Indefinite article & General article & 10 & $-0.43$ & $-0.59$ & 10/10 \\
A & Delete Indefinite article & \textit{in a/an} & 20 & $-0.27$ & $-0.37$ & 20/20 \\
A & Delete Article context & General article & 10 & $-1.02$ & $-0.67$ & 10/10 \\
A & Delete Article context & \textit{in a/an} & 20 & $-0.25$ & $-0.30$ & 20/20 \\
\addlinespace[3pt]
B & Delete Indefinite article & General article & 22 & $-0.43$ & $-0.48$ & 22/22 \\
B & Delete Indefinite article & \textit{in a/an} & 1 & $-0.36$ & $-0.62$ & 1/1 \\
B & Delete \textit{in $\langle$article$\rangle$} & General article & 22 & $-0.32$ & $-0.22$ & 22/22 \\
B & Delete \textit{in $\langle$article$\rangle$} & \textit{in a/an} & 1 & $-1.31$ & $-1.23$ & 1/1 \\
\bottomrule
\end{tabular*}\endgroup%

\end{table}

\section{Detailed Routing Measurements for Gemma 3 1B and Qwen2.5-7B}
\label{app:qap-generalization}

We trained new Top-16 SAEs and routers on the MLPs of six blocks at proportional depths in
Gemma~3 1B and Qwen2.5-7B. For Gemma we collected the MLP output before the post-feedforward normalization. For comparisons, we used the best learned router with average out-degree cap of 4. Table~\ref{tab:qap-by-block} gives the per-block statistics for both models. 

Block~3 in Qwen2.5-7B was anomalous. It had the lowest NMSE ($0.170$) by a considerable margin, yet only $49.8\%$ of its edges were helpful for reconstruction. Only $9.5\%$ of reads and $9.4\%$ of writes had an incident edge, and it also had the lowest read and write coactivation rates of $3.1\%$ and $4.5\%$, respectively. These anomalies extended to our intervention results. Block~3's edges achieved a mean sign agreement of only $42.2\%$, compared to $78.9$--$97.9\%$ across the remaining blocks. Its mean edge and full-column RAEs were substantially higher at $4.646$ and $58.081$ respectively. Indeed, Block~3 accounts for only $4.6\%$ of eligible edges but $81.0\%$ of the sum of full-column RAEs across all eligible edges. Excluding Block~3, Qwen2.5-7B's mean edge RAE was $0.769$, almost identical to Qwen2.5-1.5B's $0.768$. In 17 of the 18 MLPs studied across three models, individual edges outperformed the zero-change predictor on average, and accounting for the full router column further reduced mean RAE. Block~3 of Qwen2.5-7B was the sole exception. 

\begin{table}[htbp]
  \centering
  \caption{Additional router statistics, by mean (SD). For Qwen2.5-7B, we report statistics when evaluating over the expanded test set (see Section \ref{s:Generalization}). Coactivation and non-overlap use $M=2$. }
  \label{tab:qap-by-block}
    \resizebox{1\linewidth}{!}{%
  \begingroup%
\footnotesize%
\setlength{\tabcolsep}{2.5pt}%
\renewcommand{\arraystretch}{1.22}%
\def\qapModels#1{%
\begin{tabular}{@{}lccccccccccc@{}}
\toprule
 &  &  &  & \multicolumn{2}{c}{Coactivation} & \multicolumn{2}{c}{Non-overlap} & \multicolumn{4}{c}{Intervention} \\
\cmidrule(lr){5-6}\cmidrule(lr){7-8}\cmidrule(lr){9-12}
Model & Block & NMSE & \shortstack{Helpful\\edges (\%)} & Read (\%) & Write (\%) & Incoming & Outgoing & \shortstack{Sign\\agreement (\%)} & Edge RAE & \shortstack{Full-column\\RAE} & \shortstack{Edges with\\edge RAE $<1$ (\%)} \\
\midrule
Gemma 3 1B & 0 & 0.233 & 97.2 & \(31.6\,(27.1)\) & \(41.8\,(30.8)\) & \(0.273\,(0.364)\) & \(0.150\,(0.262)\) & \(89.2\,(25.3)\) & \(0.882\,(0.233)\) & \(0.828\,(0.869)\) & 91.2 \\
 & 3 & 0.358 & 100.0 & \(28.8\,(22.0)\) & \(29.1\,(31.4)\) & \(0.512\,(0.354)\) & \(0.152\,(0.165)\) & \(97.6\,(7.0)\) & \(0.839\,(0.160)\) & \(0.670\,(0.501)\) & 99.5 \\
 & 8 & 0.862 & 99.7 & \(18.1\,(14.5)\) & \(21.6\,(18.8)\) & \(0.462\,(0.260)\) & \(0.496\,(0.218)\) & \(97.2\,(6.7)\) & \(0.761\,(0.204)\) & \(0.541\,(0.264)\) & 99.5 \\
 & 14 & 0.672 & 99.4 & \(21.3\,(16.8)\) & \(28.9\,(22.0)\) & \(0.458\,(0.267)\) & \(0.413\,(0.229)\) & \(95.4\,(11.4)\) & \(0.785\,(0.216)\) & \(0.567\,(0.443)\) & 98.3 \\
 & 19 & 0.622 & 97.7 & \(25.7\,(18.6)\) & \(24.6\,(21.1)\) & \(0.455\,(0.260)\) & \(0.451\,(0.248)\) & \(95.1\,(14.9)\) & \(0.784\,(0.313)\) & \(0.517\,(0.350)\) & 96.5 \\
 & 25 & 0.657 & 98.8 & \(27.4\,(19.1)\) & \(35.0\,(25.7)\) & \(0.396\,(0.254)\) & \(0.433\,(0.222)\) & \(98.6\,(5.8)\) & \(0.786\,(0.221)\) & \(0.500\,(0.367)\) & 99.5 \\
\midrule
\smash{\begin{tabular}[t]{@{}l@{}}Qwen2.5-7B\\expanded\end{tabular}} & 0 & 0.519 & 99.0 & \(28.0\,(24.8)\) & \(29.1\,(23.3)\) & \(0.378\,(0.347)\) & \(0.300\,(0.267)\) & \(78.9\,(19.6)\) & \(0.897\,(0.265)\) & \(0.784\,(0.610)\) & 86.4 \\
 & 3 & 0.170 & 49.8 & \(3.1\,(4.3)\) & \(4.5\,(18.3)\) & \(0.382\,(0.342)\) & \(0.044\,(0.061)\) & \(42.2\,(35.9)\) & \(4.646\,(10.164)\) & \(58.081\,(112.774)\) & 18.0 \\
 & 9 & 0.784 & 88.6 & \(13.4\,(15.9)\) & \(14.1\,(15.6)\) & \(0.414\,(0.274)\) & \(0.501\,(0.252)\) & \(95.7\,(12.9)\) & \(0.725\,(0.424)\) & \(0.599\,(0.624)\) & 94.5 \\
 & 15 & 0.895 & 96.3 & \(11.9\,(14.5)\) & \(13.3\,(16.5)\) & \(0.436\,(0.254)\) & \(0.452\,(0.231)\) & \(93.5\,(15.3)\) & \(0.706\,(0.287)\) & \(0.663\,(0.513)\) & 94.7 \\
 & 21 & 0.830 & 97.8 & \(21.3\,(17.1)\) & \(19.7\,(19.6)\) & \(0.429\,(0.260)\) & \(0.490\,(0.249)\) & \(95.4\,(10.0)\) & \(0.720\,(0.265)\) & \(0.618\,(0.365)\) & 96.2 \\
 & 27 & 0.492 & 98.5 & \(12.3\,(15.0)\) & \(24.9\,(27.4)\) & \(0.616\,(0.276)\) & \(0.277\,(0.232)\) & \(97.9\,(11.1)\) & \(0.822\,(0.240)\) & \(0.559\,(0.570)\) & 98.2 \\
\bottomrule
#1%
\end{tabular}%
}%
\sbox0{\qapModels{}}%
\edef\qapBase{\the\dimexpr\belowbottomsep+.5\heavyrulewidth\relax}%
\edef\qapHeight{\the\dimexpr\ht0+\dp0-\qapBase-\abovetopsep-.5\heavyrulewidth\relax}%
\def\qapStroke{\vrule width\arrayrulewidth height\qapHeight depth0pt}%
\def\qapRule#1{\hfill\makebox[0pt]{\raisebox{\qapBase}[0pt][0pt]{#1}}}%
\def\qapDividers{%
  \omit&\omit&\omit&\omit\qapRule{\qapStroke}%
  &\omit&\omit\qapRule{\qapStroke}%
  &\omit&\omit\qapRule{\qapStroke}%
  &\omit&\omit&\omit&\omit\cr
}%
\resizebox{\linewidth}{!}{\qapModels{\qapDividers}}%
\endgroup%

    }
\end{table}

\section{A How-and-What Circuit in Gemma 3 1B}
\label{app:qap-gemma~circuit}

We identified a circuit in Block~14 of Gemma~3 1B illustrating how semantically distinct reads can reinforce a common write in different contexts. This circuit provides an example of the incoming non-overlap phenomenon of Section~\ref{ss:non-overlap}, where different reads contribute to the same write even when they activate separately. In this circuit, both reads feed into a common \textit{manner-interrogative} write that activates preferentially to words like ``what'', ``where'', ``how'', and ``way'' (Table~\ref{tab:gemma_examples}).  The \textit{how/manner} read responds strongly to the word ``how'' as well as expressions about the manner/degree to which something happened. The \textit{what} read responds to the word ``what'' in embedded clauses. The \textit{how/manner} read also positively routes to the \textit{how} write, which strongly prefers the word ``how''. 

\begin{figure}[htbp]
  \centering
  \includegraphics[width=.65\linewidth]{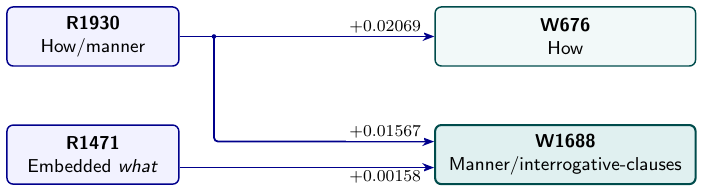}
  \caption{How-and-what circuit in Block~14 of Gemma~3 1B. Both reads connect to the shared \textit{manner-interrogative} write, while only \textit{how/manner} connects directly to the specialized \textit{how} write.}
  \label{fig:qap-gemma}
\end{figure}

\paragraph{Passage Pairs.} Similar to the article-and-preposition circuit of Section \ref{ss:CaseStudy_B}, we constructed 24 passage pairs exemplifying distinct contexts that selectively activate one of the reads. Passage A ends with ``How'' introducing a direct question, while passage B ends with ``what'' introducing an embedded clause. The \textit{manner-interrogative} write was active for both passages, whereas only one of the reads was active: \textit{how/manner} or \textit{what} on A or B respectively. An example pair is listed below, with the evaluated token position underlined:
\begin{alignat*}{2}
    &A: \text{``A bell rang inside the sealed chest.
    \underline{How}''}
    &\qquad&\text{only \textit{how/manner} active}\\
    &B: \text{``The conservator wrote down \underline{what}''}
    &&\text{only \textit{what} active}
\end{alignat*}

\paragraph{Interventions.}
We followed the intervention procedure of Section~\ref{ss:GlobalIntervention} and the previous case studies (Sections~\ref{ss:CaseStudy_A} and~\ref{ss:CaseStudy_B}). We compared the observed MLP changes with the full column predictions along both write directions
(Table~\ref{tab:qap-gemma-interventions}).

In A passages, deleting \textit{how/manner}'s contribution decreased the MLP output's projection along both write directions, consistent with its positive connections to both writes. Despite the near orthogonality of the two write directions (cosine similarity $0.099$), the intervention nonetheless produced substantial changes along both. No read or write controls were able to match its median effect, with the latter supporting the specificity of \textit{how/manner}'s effect. 

For B passages, removing \textit{what} uniformly decreased the projection along \textit{manner-interrogative}, also consistent with its positive connection. Interestingly, despite the absence of a direct edge from \textit{what} to \textit{how}, removing \textit{what} decreased the MLP output's projection along \textit{how} in all 24 passages. QAP correctly predicted the direction
of this change in every passage, although it consistently underestimated its magnitude. Overlap between the two write directions alone was insufficient to explain this change. After projecting the observed MLP output changes onto the orthogonal complement of the \textit{manner-interrogative} direction, the decrease along \textit{how} persisted in all 24 passages. Post-hoc analysis revealed that the \textit{what} read routed to two additional writes not pictured in Figure~\ref{fig:qap-gemma}. All three connected writes had positive cosine similarity with \textit{how}, and the two omitted writes accounted for $86.6\%$ of the predicted decrease. After projecting the observed MLP changes onto the orthogonal complement of the three write directions' span, the decrease now persisted in only 6/24 passages. This illustrates how the geometry of the write dictionary can account for directional relationships beyond what is explicitly represented by individual edges.

\begin{table}[tbp]
    \centering
    \caption{How-and-what circuit. Two examples of strongly activating snippets for each circuit feature.}
    \begingroup%
\footnotesize\spaceskip=.25em%
\setlength{\tabcolsep}{1.2pt}%
\renewcommand{\arraystretch}{1.15}%
\begin{tabular*}{\linewidth}{@{\extracolsep{\fill}}llll@{}}
\toprule
Type & Feature & \multicolumn{2}{c}{Activating snippets} \\
\midrule
Read & How/manner & \ldots\,psychically blind ? ? ( 3 ) \underline{How} & \ldots\,yourself in here '' . `` \underline{How}da \\
Read & \textit{\ldots what \ldots} & \ldots\,He then launched into \underline{what} & \ldots\,read in `` The Hound Of Heaven '' \underline{what} \\
\addlinespace[3pt]
Write & Manner/interrogative-clauses & The \underline{way} & \ldots\,a subtle difference in the \underline{way} \\
Write & How & \ldots\,the body . So you see \underline{how} & \ldots\,in spite of himself . And \underline{how} \\
\bottomrule
\end{tabular*}%
\endgroup%

    \label{tab:gemma_examples}
\end{table}
\begin{table}[b]
    \centering
    \caption{Interventions on the how-and-what circuit. We deleted a read contribution and measured the change along both write directions, for both the QAP prediction and the observed MLP change.}
    \label{tab:qap-gemma-interventions}
    \resizebox{0.8\linewidth}{!}{%
        \begingroup\small
\setlength{\tabcolsep}{2pt}\renewcommand{\arraystretch}{1.15}%
\begin{tabular*}{\linewidth}{@{\extracolsep{\fill}}cllccccc@{}}
\toprule
\multirow{2.6}{*}{Passage} & Read & Measured & \multicolumn{2}{c}{Median $\Delta$} & Sign & \multicolumn{2}{c}{Matched rank} \\
\cmidrule(lr){4-5}\cmidrule(l){7-8}
 & deleted & write & QAP Prediction & MLP & matches & Read & Write \\
\midrule
A & How/manner & Manner/interrogative & $-0.338$ & $-0.579$ & 24/24 & 0/32 & 0/32 \\
A & How/manner & How & $-0.427$ & $-0.679$ & 24/24 & 0/32 & 0/32 \\
B & \textit{what} & Manner/interrogative & $-0.038$ & $-0.297$ & 24/24 & 0/32 & 0/32 \\
B & \textit{what} & How & $-0.014$ & $-0.088$ & 24/24 & 0/32 & 1/32 \\
\bottomrule
\end{tabular*}\endgroup%
    }
\end{table}

\end{document}